\documentclass[10pt,twocolumn,letterpaper]{article}

\usepackage[pagenumbers]{cvpr} 

\definecolor{cvprblue}{rgb}{0.21,0.49,0.74}
\usepackage[pagebackref,breaklinks,colorlinks,allcolors=cvprblue]{hyperref}

\def\confName{CVPR}
\def\confYear{2027}

  \usepackage{fontawesome5}
  \usepackage[table]{xcolor}
  \usepackage{array}
  \usepackage{tabularx}
  \usepackage{multirow}
  \usepackage{mathtools}
  \usepackage{physics}
  \usepackage{amssymb}
  \usepackage{pifont}

  \newcommand\modelname{DUAL-Med}
  \newcommand{\cmark}{\ding{51}}%

\definecolor{cvprblue}{rgb}{0.21,0.49,0.74}
\definecolor{customgreen}{HTML}{70AD47}
\definecolor{customred}{HTML}{E3201E}

\newcolumntype{P}[1]{>{\centering\arraybackslash}p{#1}}

\usepackage{environ}
\usepackage{etoolbox}

\newlength{\myl}
\let\origequation=\equation
\let\origendequation=\endequation
\RenewEnviron{equation}{
  \settowidth{\myl}{$\BODY$}                       
  \origequation
  \ifdimcomp{\the\linewidth}{>}{\the\myl}
  {\ensuremath{\BODY}}                             
  {\resizebox{0.97\linewidth}{!}{\ensuremath{\BODY}}}  
  \origendequation
}

\def\eg{\emph{e.g.}} 

\def\ie{\emph{i.e.}} 

\def\vs{\emph{vs.}}

\title{\modelname{}: Dynamic Unified Aggregation of Layerwise Representations for Global-Local Medical Vision-Language Pre-training}

\author{Siyi Du$^1$
\quad Yizeng Han$^2$
\quad Fei Du$^2$
\quad Chaohui Yu$^2$
\quad Fan Wang$^2$
\quad Chen Qin$^{1\star}$\\
$^1$Department of Electrical and Electronic Engineering, Imperial College London, London, UK\\
$^2$DAMO Academy, Alibaba Group \\
{\tt\small \{s.du23, c.qin15\}@imperial.ac.uk}, {\small $^{\star}$Corresponding author}
}

\begin{document}
\maketitle
\begin{abstract}
Vision-language pre-training (VLP) is promising for learning transferable representations from scans and radiology reports. Existing methods learn global semantics but struggle to capture the fine-grained local details. Recent efforts incorporate dense-aware vision-only self-supervised learning (SSL), yet leave rich spatial information within the visual encoder underexploited, limiting their ability to capture subtle anatomical cues in volumetric medical images. To address this limitation, we propose \modelname{} (\textbf{D}ynamic \textbf{U}nified \textbf{A}ggregation of \textbf{L}ayerwise Representations), a novel VLP framework that adaptively exploits complementary spatial information for global-local representation learning in 3D medical imaging. Since different samples may require varied spatial cues, \modelname{} proposes simple yet effective dynamic layer fusion (DyLF) that adaptively integrates information across the visual hierarchy for input-specific spatial representation learning. We further propose group-wise regularization to promote diverse feature utilization across encoder depth groups. To guide fine-grained representation learning in DyLF, we design hierarchical masked image modeling to enhance spatial local cues, coupled with contrastive image-text learning to preserve global semantics. Extensive experiments on multiple 3D computed tomography (CT) datasets show that \modelname{} outperforms state-of-the-art (SOTA) VLPs, vision-only SSL methods, and their combinations across semantic and dense tasks. Our code will be released upon acceptance.
\end{abstract}

\section{Introduction}
Medical image analysis is central to modern healthcare, yet imposes a substantial workload on clinicians, particularly when analyzing volumetric (3D) scans~\cite{hricak2021medical,kalender2011computed}. With recent advances in deep learning, automated medical image analysis has emerged as a promising paradigm for alleviating this burden, supporting tasks such as disease diagnosis, abnormality detection, and lesion segmentation~\cite{shen2017deep,singh20203d,pinto2023artificial}. However, these methods typically rely on large-scale expert annotations, which are costly and labor-intensive to obtain, thereby limiting their scalability and broader clinical adoption. Meanwhile, hospitals routinely accumulate vast repositories of scans paired with unstructured radiology reports that contain rich diagnostic information. Vision-language pretraining (VLP)~\cite{radford2021learning,blankemeier2026merlin}, which leverages such naturally co-occurring image-text pairs, offers a compelling avenue to learn transferable representations for diverse downstream tasks without exhaustive task-specific manual labeling.

\begin{figure}[t]
\centering
\includegraphics[width=0.75\columnwidth]{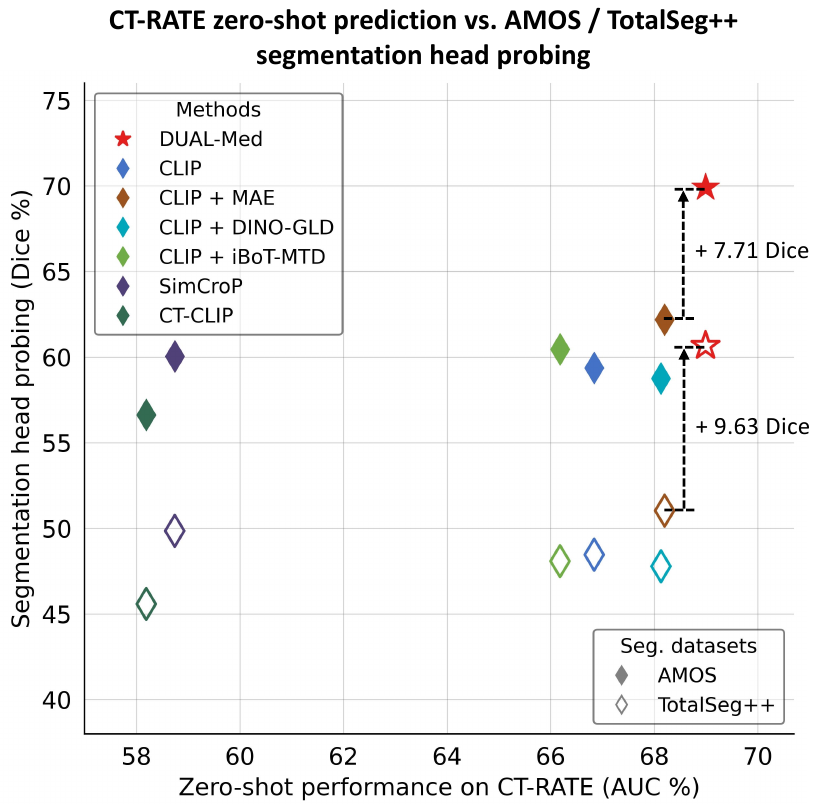} 
\caption{Results of zero-shot prediction \vs~segmentation head probing for models pre-trained on Merlin. \modelname{} achieves the best overall performance among competing methods. Complete results are provided in Tab.~\ref{tab:SOTA}-\ref{tab:SSL}.}
\label{fig:teaser}
\vspace{-9pt}
\end{figure}

To support both image-level recognition and spatially detailed analysis, a critical challenge is to learn representations that capture both global semantics and fine-grained local information. However, existing medical VLP methods typically rely on contrastive language-image pre-training (CLIP)~\cite{wang2022medclip,Hamamci2026Generalist,blankemeier2026merlin}, which primarily emphasizes global semantic abstraction, overlooking spatial local cues for dense prediction~\cite{wang2025simcrop,naeem2024silc}. Vision-only self-supervised learning (SSL) methods, \eg, masked image modelling~\cite{zhou2021image} and cross-view consistency~\cite{caron2021emerging}, can improve on the global methods but lack the explicit text-image alignment required for zero-shot classification. Neither approach alone addresses the challenge of joint global-local representation learning. Recent work has attempted to tackle this by combining CLIP with vision-only SSL, yielding improvements on 2D natural images~\cite{maninis2025tips,tschannen2025siglip}. However, these CLIP-SSL approaches can fail when adapted to 3D medical images. In volumetric scans, anatomical structures often exhibit low-contrast boundaries~\cite{zhou2019high} or a small spatial extent~\cite{zhou2017deep,ji2022amos}, which poses particular challenges for learning fine-grained local representations and global semantics associated with these subtle structures. In our CT experiments, we have found that augmenting CLIP with representative DINO- or iBoT-style vision-only SSL objectives~\cite{naeem2024silc,maninis2025tips} does not consistently improve both abnormality recognition and structure segmentation, and even degrades performance on one of the two tasks (Fig.~\ref{fig:teaser},\ref{fig:sample_seg},\ref{fig:pca_sim}). These observations motivate looking beyond the direct combination of pre-training objectives to how anatomical information is represented and integrated within the visual encoder for medical VLPs.

Existing VLP approaches have largely focused on the design of pre-training objectives, ignoring the rich spatial information distributed across the visual feature hierarchy. Shallower layers can capture local details, while deeper layers tend to extract broader anatomical context~\cite{ronneberger2015unet,hatamizadeh2022unetr}. This neglect limits the exploitation of complementary information beneficial for representing subtle structures. In addition, different samples may require varying levels of spatial cues that can be mostly exploited for effective representation learning~\cite{luo2025rethinking,oktay2018attention}, whereas the fixed designs of prior VLPs do not have the capability to handle this variability. Therefore, the abundant anatomical information already encoded within the visual encoder is not fully exploited for global-local learning in medical VLPs. Although very few vision-only SSL methods~\cite{wu2024voco,tang2025hi} have considered this by incorporating a manually selected, fixed subset of intermediate features, they cannot support image-text alignment tasks due to the lack of language supervision, nor can they deal with differing spatial knowledge needs across samples.

In this work, to address the aforementioned limitations, we introduce \modelname{}, a new dynamic unified VLP framework that proposes to effectively and dynamically exploit hierarchical anatomical information for global-local representation learning in 3D medical images. \modelname{} proposes dynamic layer fusion (DyLF), which adaptively aggregates layerwise representations based on sample-specific characteristics, integrating complementary anatomical cues. To fully explore the visual hierarchy, we further introduce novel groupwise layer regularization (G-Reg), which aims to promote diverse feature utilization across encoder depth groups. To guide DyLF toward spatially informative feature aggregation, we design tailored hierarchical masked image modeling (H-MIM) for fine-grained local representation learning, coupled with CLIP to preserve language-aligned semantics. Experiments showcase \modelname{}'s outperformance over the compared baselines/SOTAs, \eg, it improves segmentation Dice by 7.71\% and zero-shot AUC by 0.79\%, respectively (Fig.~\ref{fig:teaser}).

Our contributions can be summarized as follows. (1) To the best of our knowledge, we are the first to investigate dynamic hierarchical representations for global-local representation learning in medical VLP. (2) We design \modelname{}, a novel unified VLP framework that proposes DyLF and G-Reg for adaptive layerwise feature fusion, together with H-MIM and CLIP for spatially informative and globally semantic representation learning. (3) We systematically evaluate representative CLIP-SSL baselines on volumetric data, demonstrating the limitations of simply combining different pre-training objectives. (4) Experiments on multiple 3D CT datasets show that \modelname{} outperforms prior VLP and vision-only SSL SOTAs, as well as CLIP-SSL baselines, across dense and semantic tasks. In particular, \modelname{} achieves substantial gains in segmentation head probing, with DyLF introducing only 0.74M additional parameters (0.3\% of the total model parameters).

\section{Related Work}

\noindent\textbf{Medical Vision-Language Pre-training (VLP)} aims to learn multimodal representations from medical images and text (\eg, radiology reports)~\cite{zhao2025clip,agrawal2025pillar,zhang2026fane}. These methods have achieved remarkable success in 2D imaging~\cite{wang2022medclip,liu2024g2d,wu2023medklip} and have recently been extended to 3D imaging~\cite{cao2024bootstrapping,he2024unified,zhao2026towards,zhang2026expert,shi2026disease}. Several studies~\cite{shui2025large,cao2025boosting} improve fine-grained alignment between anatomical regions and report sentences but require anatomy-level annotations generated by additional models. SimCrop~\cite{wang2025simcrop} alleviates this by implicitly associating sentences with their most similar visual patches through similarity-driven alignment, whereas it exhibits degraded zero-shot performance (see Fig.~\ref{fig:teaser}). Overall, prior VLP methods mainly focus on semantic feature extraction, without explicitly modeling spatially detailed hierarchical representations essential for dense tasks. 


\begin{figure*}[t]
\centering
\includegraphics[width=0.95\textwidth]{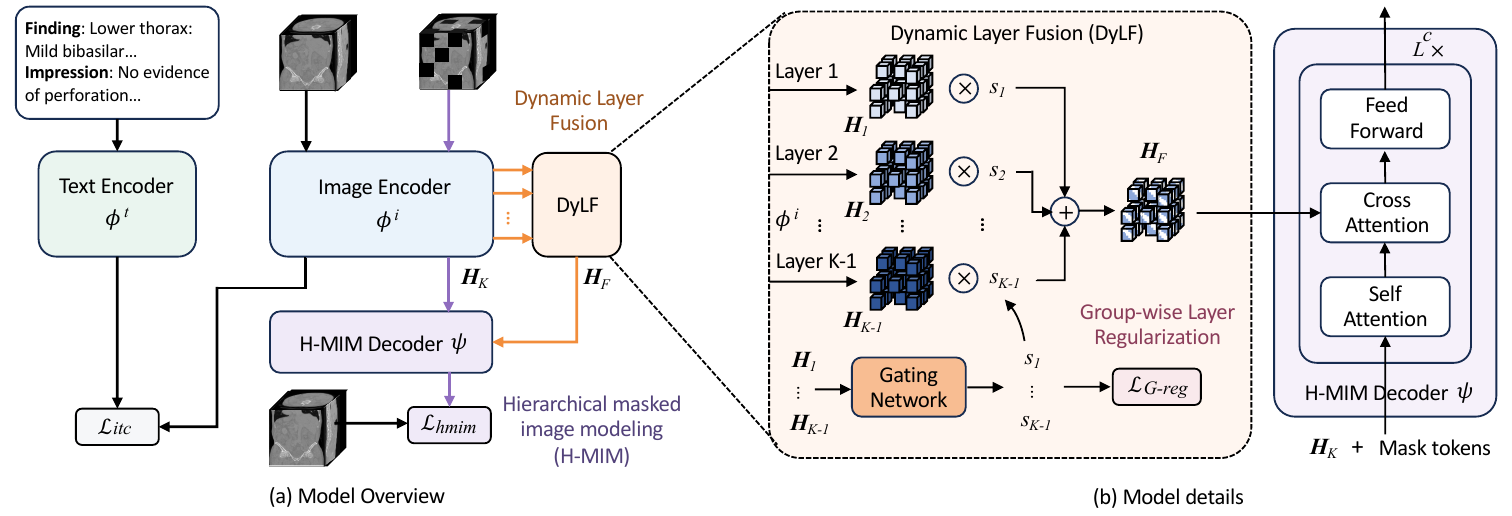}
\caption{(a) Overall framework of \modelname{}, which adaptively aggregates layerwise visual features via DyLF and is pre-trained with hierarchical masked image modeling $\mathcal{L}_{hmim}$ and image-text contrastive learning $\mathcal{L}_{itc}$ for global-local representation learning. (b) Details of DyLF, where groupwise layer regularization $\mathcal{L}_{G\text{-}reg}$ encourages diverse feature utilization across layer groups.
}
\label{fig:model}
\vspace{-7pt}
\end{figure*}

\noindent\textbf{Vision-Only SSL Pre-training} methods~\cite{gui2024survey}, which learn transferable representations from unlabeled images, have achieved success in both natural image~\cite{chen2020simple,caron2021emerging} and medical domains~\cite{wu2025large,tang2025hi,tang2022self}. MAE-style masked reconstruction~\cite{he2022masked,gao2022mcmae,khirodkar2024sapiens} and DINO/iBOT-style self-distillation~\cite{caron2021emerging,zhou2021image,simeoni2025dinov3} are two representative paradigms that show potential in dense prediction transfer. Due to the lack of explicit language supervision, these SSL approaches do not directly support tasks requiring image-text alignment, \eg, retrieval or zero-shot classification. Recent studies have combined these SSL objectives with CLIP for global-local representation learning~\cite{maninis2025tips,naeem2024silc,wald2025comprehensive,claessens2026scaling,wang2025simcrop}. However, these CLIP-SSL combinations largely overlook rich, complementary spatial information across the encoder depths, potentially failing to capture subtle anatomical details in 3D medical images. By contrast, \modelname{} addresses this gap by dynamic hierarchical representation learning in a unified VLP framework.

\noindent\textbf{Hierarchical Representations} are widely used in dense prediction to leverage complementary information across encoder depths. Conventional designs pass features from predefined encoder stages to the decoder through skip connections or multi-scale fusion~\cite{lei2026versatile,cheng2022masked,liu2024glid,ronneberger2015unet,hatamizadeh2022unetr}. Recent studies introduce adaptive encoder-feature fusion using mixture-of-experts (MoE)~\cite{luo2025rethinking} or attention~\cite{wang2022uctransnet,wang2024narrowing}. However, these mechanisms focus on adapting encoder features to different decoding stages for supervised segmentation tasks. In contrast, to the best of our knowledge, we are the first to explore sample-adaptive layerwise aggregation during vision-language pre-training to learn hierarchical representations transferable to downstream dense tasks.

\section{Method}\label{sec:method}
In this section, we present \modelname{}, a unified 3D medical VLP framework with dynamic aggregation of layerwise features for global-local representation learning. We formulate the problem, introduce the overall framework, and then describe the key components of \modelname{} in detail.

\subsection{Problem Formulation and Framework}
Let $\mathcal{X} = \{\mathbf{x}^i_b, \mathbf{x}^t_b\}^B_{b=1}$ be a mini-batch of $B$ image-text pairs, where $\mathbf{x}^i \in \mathbb{R}^{D \times H \times W}$ is a 3D medical volume and $\mathbf{x}^t$ is the corresponding radiology report comprising the \emph{Findings} and \emph{Impression} sections. Similar to~\cite{wang2025simcrop,shui2025large}, we adopt a 3D Vision Transformer (ViT)~\cite{dosovitskiyimage} as the image encoder $\phi^i$ (Fig.~\ref{fig:model}). Each image is partitioned into $N^i$ non-overlapping 3D patches and fed into $\phi^i$, which consists of $K$ successive transformer layers. This produces layerwise representations $\mathbf{H}_k \in \mathbb{R}^{N^i \times C}$, where $k = 1, \dots, K$. In parallel, we extract text representations $\mathbf{T} \in \mathbb{R}^{N^t \times C}$ from BERT~\cite{devlin2019bert}, where $N^t$ denotes the number of text tokens.

The goal of \modelname{} is to learn a unified image encoder that produces input-adaptive hierarchical representations capturing fine-grained local details while preserving global semantic information. To achieve this, \modelname{} proposes two key components: (1) dynamic layer fusion (DyLF) with groupwise layer regularization (G-Reg) for adaptive aggregation of layerwise features (Fig.~\ref{fig:model}(b)); and (2) hierarchical masked image modeling (H-MIM, Fig.~\ref{fig:model}(a)) to promote fine-grained spatial representation learning across layers. We introduce DyLF in Sec.~\ref{sec:DyLF}, discuss \modelname{}'s pre-training objectives in Sec.~\ref{sec:pretraining}, and describe how dynamically fused representations are transferred to downstream dense prediction tasks in Sec.~\ref{sec:downstream_transfer}.

\subsection{Dynamic Layer Fusion (DyLF)}\label{sec:DyLF}

A central contribution of \modelname{} is DyLF, which adaptively aggregates complementary visual information across encoder depths to learn a hierarchical spatial representation tailored to each input sample (see Fig.~\ref{fig:model}(b)). Specifically, DyLF consists of two steps: \emph{hierarchical layer importance estimation} and \emph{dynamic layer aggregation}.


\noindent\textbf{\emph{Hierarchical Layer Importance Estimation:}} To form an optimal spatial representation, different samples may rely on distinct ways of integrating local fine-grained cues and high-level semantic context. Moreover, how this structural/semantic information is distributed across encoder layers may vary across inputs. To adapt to such sample-dependent variations, we propose to estimate layer importance based on each sample's own representation hierarchy,  using a lightweight gating network conditioned on intermediate encoder features (Fig.~\ref{fig:model}(b)).







To construct the hierarchical feature context, we first extract a compact descriptor from each layer that summarizes its feature content. Given the $k$-th intermediate representation $\mathbf{H}_k$, the layer descriptor is obtained by applying global average pooling over the token dimension, followed by a layer-specific down-projection matrix $\mathbf{W}_k \in \mathbb{R}^{C \times C'}$:
\begin{align}\label{eq:summary}
\bar{\mathbf{h}}_k = (\frac{1}{N^i} \sum_{j=1}^{N^i} \mathbf{H}_k[j])\mathbf{W}_k, \quad k = 1, \dots, K{-}1.
\end{align}
We then form a unified context representation by concatenating these descriptors and feed it into a lightweight gating network $f$ to estimate the importance of all intermediate layers. $f$ is implemented as a two-layer multi-layer perceptron (MLP) to produce importance weights $\mathbf{s}$:
\begin{align}
(s_1, \dots, s_{K-1}) = \mathrm{Softmax}\!\left(f\!\left([\bar{\mathbf{h}}_1; \dots; \bar{\mathbf{h}}_{K-1}]\right)\right),
\end{align}
where $[\cdot;\cdot]$ denotes concatenation.


\noindent\textbf{\emph{Dynamic Layer Aggregation:}}
To adaptively compose multi-level features for each input, we aggregate intermediate representations using the input-specific importance weights $\mathbf{s}$. The resulting dynamically fused hierarchical representation $\mathbf{H}_F$ is computed as:
\begin{align}
\mathbf{H}_F = \sum_{k=1}^{K-1} s_k \cdot \mathbf{H}_k.
\end{align}
\noindent We optimize $\mathbf{H}_F$ using the H-MIM objective, which will be introduced in Sec.~\ref{sec:pretraining}. This encourages the fused representation to extract fine-grained spatial information.



\noindent\textbf{Groupwise Layer Regularization (G-Reg):} While DyLF enables adaptive layer fusion, its importance weights may become overly concentrated within a narrow depth range, potentially limiting the utilization of hierarchical features. Inspired by expert utilization balancing in MoE models~\cite{shazeer2017outrageously,luo2025rethinking}, we propose to balance layer utilization through regularization. However, unlike prior methods that combine outputs from parallel experts~\cite{shazeer2017outrageously,luo2025rethinking}, DyLF aggregates features from many sequential encoder layers, where neighboring layers may encode overlapping information. Direct layerwise balancing could therefore push the model to aggregate redundant features, diluting the contributions of more informative layers. To address this limitation, as shown in Fig.~\ref{fig:model}(b), we propose G-Reg to encourage sufficient attention across different depth groups while allowing flexible layer weighting within each group. 

Specifically, we partition the $K{-}1$ intermediate layers into $M$ groups, denoted as ${G_1, G_2, \dots, G_M}$, corresponding to representations at different hierarchical levels. For example, for a 12-layer encoder, we set $M=3$ and define $G_1 = \{1,2,3,4\}$, $G_2 = \{5,6,7,8\}$, and $G_3 = \{9,10,11\}$. The regularization loss $\mathcal{L}_{G\text{-}reg}$ penalizes groups whose cumulative weight is smaller than a threshold $\delta \in (0,1/M]$:
\begin{align}
\mathcal{L}_{G\text{-}reg} = \frac{1}{B} \sum_{b=1}^B \sum_{m=1}^{M} \max\!\left(0,\; \delta - \sum_{k \in G_m} s_{b,k} \right).
\end{align}

\subsection{Tailored Pre-training Objectives}\label{sec:pretraining}
To learn spatially informative local representations in DyLF while preserving global semantics, \modelname{} proposes hierarchical masked image modeling (H-MIM), coupled with image-text contrastive (ITC) learning (Fig.~\ref{fig:model}(a)).

\noindent\textbf{Image-Text Contrastive Learning (ITC):}
Following standard VLP practice~\cite{radford2021learning}, we employ an ITC loss that aligns image and text representations ($\mathbf{v}$ and $\mathbf{t}$) in a shared feature space to learn globally semantic image representations. The symmetric InfoNCE~\cite{oord2018representation} loss can be formulated as:
\begin{equation}
\mathcal{L}_{itc} = -\frac{1}{2B}\sum_{b=1}^{B}\bigg[\log\frac{e^{\mathrm{\Upsilon}(\mathbf{v}_b, \mathbf{t}_b)/\tau}}{\sum_{j=1}^{B} e^{\mathrm{\Upsilon}(\mathbf{v}_b, \mathbf{t}_j)/\tau}} + \log\frac{e^{\mathrm{\Upsilon}(\mathbf{t}_b, \mathbf{v}_b)/\tau}}{\sum_{j=1}^{B} e^{\mathrm{\Upsilon}(\mathbf{t}_b, \mathbf{v}_j)/\tau}}\bigg],
\end{equation}
\noindent where $\mathbf{v}_b$ and $\mathbf{t}_b$ are derived by average pooling the image and text representations $\mathbf{H}_K$ and $\mathbf{T}$, respectively, followed by projection into the shared space. Here, $\mathrm{\Upsilon}(\cdot,\cdot)$ denotes cosine similarity, and $\tau$ is a temperature parameter.



\noindent\textbf{Hierarchical Masked Image Modeling (H-MIM)} is designed to guide DyLF to learn adaptive hierarchical representations that preserve spatially coherent and fine-grained local information. To achieve this, we propose to reconstruct masked regions of the input image using the dynamically fused representation $\mathbf{H}_F$ produced by DyLF (Fig.~\ref{fig:model}(b)). We randomly mask $\rho \times 100\%$ of input patches and feed the remaining visible patches into the encoder $\phi^i$ to obtain layerwise representations $\{\mathbf{H}_k\}^K_{k=1}$. The final-layer representation $\mathbf{H}_K$ is then concatenated with learnable mask tokens to form the initial decoder input $\mathbf{M}$. 




To provide reconstruction supervision for DyLF, we propose the H-MIM decoder $\psi$ that incorporates information from $\mathbf{H}_F$ into the decoder features via cross-attention (CA). Specifically, the decoder consists of $L^c$ transformer layers, each including self-attention, CA, and a feed-forward MLP. In the $l$-th layer, CA is formulated as:
\begin{align}
\mathrm{CA}(\mathbf{Q}_l, \mathbf{K}_l, \mathbf{V}_l) = \mathrm{Softmax}\left(\mathbf{Q}_l \mathbf{K}_l^\top / \sqrt{d_k}\right)\mathbf{V}_l,
\end{align}
\noindent where $\mathbf{Q}_l = \mathbf{E}_{l-1}\mathbf{W}^Q_l$, $\mathbf{K}_l = \mathbf{H}_F\mathbf{W}^K_l$, $\mathbf{V}_l = \mathbf{H}_F\mathbf{W}^V_l$, $\mathbf{E}_0=\mathbf{M}$, and $\mathbf{W}_l$ are learnable projection matrices. The final decoder output is linearly projected to obtain the reconstructed image $\hat{\mathbf{x}}$. The H-MIM loss is computed over the masked patches using mean squared error (MSE):
\begin{align}
\mathcal{L}_{hmim}
= \frac{1}{B}\sum_{b=1}^{B}
\operatorname{MSE}(\hat{\mathbf{x}}_b,\mathbf{x}_b),
\end{align}




\noindent\textbf{Overall Loss.} The pre-training loss for \modelname{} can be written as: $\mathcal{L} = \mathcal{L}_{itc} +  \mathcal{L}_{hmim} + \lambda\, \mathcal{L}_{G\text{-}reg}$,
where $\lambda$ controls the contribution of $\mathcal{L}_{G\text{-}reg}$.



\subsection{Downstream Transfer with DyLF}\label{sec:downstream_transfer}

\begin{figure}[t]
\centering
\includegraphics[width=0.95\columnwidth]{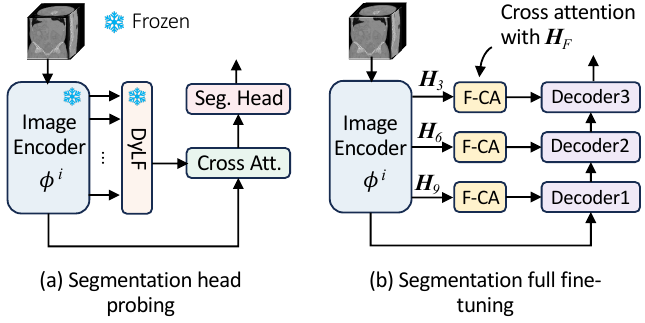}
\caption{Downstream segmentation transfer. (a) Head probing with $\phi^i$ and DyLF frozen; (b) Full fine-tuning with a U-shaped encoder--decoder architecture, where feature cross-attention (FCA) modules complement skip connections using $\mathbf{H}_F$.}
\label{fig:segmentation}
\vspace{-5pt}
\end{figure}

One advantage of \modelname{} is that the DyLF module, pre-trained end-to-end with the encoder, can be directly transferred to downstream dense prediction tasks to provide input-adaptive representations that capture fine-grained spatial cues. We consider two segmentation settings (Fig.~\ref{fig:segmentation}).

\noindent\textbf{Segmentation Head Probing} is designed to directly evaluate the intrinsic spatial quality and transferability of the learnt dense representations (Fig.~\ref{fig:segmentation}(a)). Specifically, we freeze the pre-trained image encoder and DyLF and train only a CA layer and a lightweight segmentation head. The CA layer fuses the final encoder representation with $\mathbf{H}_F$, allowing the segmentation head to exploit both high-level semantic features and adaptive multi-layer spatial cues.

\noindent\textbf{Segmentation Full Fine-tuning} assesses the efficacy of the pre-trained model as an initialization for downstream task adaptation (Fig.~\ref{fig:segmentation}(b)). Following~\cite{wu2025large}, we adopt UNETR~\cite{hatamizadeh2022unetr}, a multi-scale decoder architecture that progressively upsamples selected encoder features (\eg, layers $3, 6, 9$ for a 12-layer encoder). We further introduce feature cross-attention (FCA) between each selected feature and $\mathbf{H}_F$, enabling the decoder to incorporate the dynamically aggregated hierarchical information.

\section{Experiment}
\noindent\textbf{Datasets and Evaluation Metrics:} Following~\cite{blankemeier2026merlin}, we employ Merlin~\cite{blankemeier2026merlin}, a publicly available dataset containing 25,367 3D abdominal CT scans paired with reports, for pre-training. For downstream evaluation, CT-RATE~\cite{Hamamci2026Generalist}, a large-scale chest CT dataset, is used for zero-shot and fine-tuned classification. TotalSeg++~\cite{guo2025towards} and AMOS~\cite{ji2022amos} are used for segmentation evaluation. Unless otherwise specified, all models are pre-trained on Merlin. We additionally evaluate pre-training on CT-RATE in the ablation study (Fig.~\ref{fig:ctrate_pretrain}). Further dataset details are in Sec. A of the supplementary material (supp.). As done in~\cite{wang2025simcrop,shui2025large}, we report the area under the curve (AUC) for classification tasks and the Dice score for segmentation tasks.

\begin{table*}[tb]
  \centering
    \caption{Comparison of \modelname{} with vision-only SSL and VLP methods on CT-Rate, TotalSeg++, and AMOS22. {\small \faSnowflake[regular]} denotes segmentation head probing with the image encoder and DyLF frozen, while \faFire* represents UNETR-based full fine-tuning (Sec.~\ref{sec:downstream_transfer}).
  }
  \resizebox{1\textwidth}{!}{\begin{tabular}{p{34mm}P{17mm}P{17mm}P{17mm}P{17mm}P{17mm}P{17mm}P{17mm}P{17mm}P{17mm}}
    \hline
    Model & Vision & \small Pre-training   & \multicolumn{2}{c}{Segmentation} & \multicolumn{2}{c}{Segmentation} & Zero-shot  & \multicolumn{2}{c}{Classification} \\
    ~ & Backbone & \#Param.  & \multicolumn{2}{c}{TotalSeg++  Dice (\%) $\uparrow$}  & \multicolumn{2}{c}{AMOS  Dice (\%) $\uparrow$} & CT-RATE & \multicolumn{2}{c}{CT-RATE AUC (\%) $\uparrow$ } \\
    ~ & ~ & (M)   & \small\faSnowflake[regular]  & \faFire* & \small\faSnowflake[regular] & \faFire* & AUC (\%) $\uparrow$ & 10\% & 100\% \\
    \hline
    \multicolumn{10}{l}{\textit{(a) Vision-Only SSL Pre-training (VP) Methods}} \\
    MAE~\cite{he2022masked} & ViT-B/16 & 108.62  & 37.70 & 87.35 & 49.78 & 87.30 & -- & 71.76 & 72.81 \\
    Hi-End-MAE~\cite{tang2025hi} & ViT-B/16 & 103.97  & 51.13 & 86.27 & 62.28 & 86.62 & -- & 71.47 & 71.98 \\
    VoCo-v1~\cite{wu2024voco} & Swin-B & 127.84  & 44.36 & 80.52 & 51.06 & 86.90 & -- & 65.03 & 63.93 \\
    VoCo~\cite{wu2025large} & Swin-B & 56.44  & \underline{57.07} & 79.86 & \underline{63.05} & 86.69 & -- & 70.35 & 70.83 \\
    \hline
    \multicolumn{10}{l}{\textit{(b) VLP Methods}} \\
    CLIP~\cite{radford2021learning} & ViT-B/16 & 207.48  & 48.46 & \underline{87.80} & 59.36 & 87.54 & \underline{66.84} & 75.78 & 76.95 \\
    SimCroP~\cite{wang2025simcrop} & ViT-B/16 & 205.63   & 49.85 & 84.62 & 60.04 & 85.82 & 58.74 & 69.33 & 69.18 \\
    CT-CLIP~\cite{Hamamci2026Generalist} & ViViT & 133.02  & 45.58 & 85.66 & 56.63 & 85.98 & 58.19 & 68.60 & 68.50 \\
    Merlin~\cite{blankemeier2026merlin} & ResNet152 & 270.94  & 23.48 & 86.31 & 24.02 & \underline{87.61} & 51.79 & \underline{76.17} & \underline{77.68} \\
    \rowcolor{gray!25}
    \modelname{} & ViT-B/16 & 222.43   & \textbf{60.66}  & \textbf{88.50}  & \textbf{69.90}  & \textbf{87.64} & \textbf{68.99}  & \textbf{76.69}   & \textbf{77.93} \\
    \hline
  \end{tabular}}
  \label{tab:SOTA}
  \vspace{-7pt}
\end{table*}

\begin{table*}[tb]
  \centering
    \caption{Comparison of \modelname{} and  CLIP combined with representative vision-only SSL pre-training objectives.
  }
  \resizebox{1\textwidth}{!}{\begin{tabular}{p{36mm}P{16mm}P{16mm}P{17mm}P{17mm}P{17mm}P{17mm}P{17mm}P{17mm}P{17mm}}
    \hline
    Model & Vision & \small Pre-training   & \multicolumn{2}{c}{Segmentation} & \multicolumn{2}{c}{Segmentation} & Zero-shot  & \multicolumn{2}{c}{Classification} \\
    ~ & Backbone & \#Param.  & \multicolumn{2}{c}{TotalSeg++  Dice (\%) $\uparrow$}  & \multicolumn{2}{c}{AMOS  Dice (\%) $\uparrow$} & CT-RATE & \multicolumn{2}{c}{CT-RATE AUC (\%) $\uparrow$ } \\
    ~ & ~ & (M)   & \small\faSnowflake[regular]  & \faFire* & \small\faSnowflake[regular] & \faFire* & AUC (\%) $\uparrow$ & 10\% & 100\% \\
    
    \hline
    CLIP~\cite{radford2021learning} & \multirow{5}{*}{ViT-B/16} & 207.48  & 48.46 & 87.80 & 59.36 & 87.54 & 66.84 & 75.78 & 76.95 \\
    CLIP + DINO-LGD~\cite{caron2021emerging} & & 226.22  & 47.78 & \underline{88.10} & 58.75 & \underline{87.58} & 68.13 & 76.61 & \underline{78.12} \\
    CLIP + iBoT-MTD~\cite{zhou2021image} & & 215.87  & 48.08 & 87.66 & 60.45 & 87.51 & 66.18 & 76.20 & 77.36 \\
    CLIP + MAE~\cite{he2022masked} & & 217.24  & \underline{51.03} &  87.91 &  \underline{62.19} &  87.42 & \underline{68.20} & \textbf{76.73} & \textbf{78.16} \\
    \rowcolor{gray!25}
    \modelname{} & & 222.43  & \textbf{60.66} & \textbf{88.50}  & \textbf{69.90}  & \textbf{87.64} & \textbf{68.99} & \underline{76.69} & 77.93 \\
    \hline
  \end{tabular}}
  \label{tab:SSL}
  \vspace{-5pt}
\end{table*}

\noindent\textbf{Implementation Details:} Following~\cite{wang2025simcrop}, we used a 3D ViT-B/16~\cite{dosovitskiyimage} as the image encoder, with a patch size of $8 \times 16 \times 16$, and a pre-trained CXR-BERT~\cite{boecking2022making} as the text encoder. Input volumes were resized to $112 \times 224 \times 224$. For segmentation head probing, we used a 2-layer convolutional neural network (CNN) as the segmentation head. Prior to pre-training on medical datasets, \modelname{} and all baselines sharing the same vision backbone were initialized with Perception Encoder~\cite{bolya2026perception} weights. SimCroP and CT-CLIP retained their original initialization and architecture settings, respectively, following their official implementations. Following~\cite{radford2021learning}, the learnable temperature parameter $\tau$ in $\mathcal{L}_{itc}$ was initialized to $0.07$. We set $M=3$, $\rho=0.75$, $\delta=0.1$, and $\lambda=0.05$. Detailed implementation settings for all models are provided in Sec. A of supp..

\subsection{Comparing Against SOTA Methods}

We compared \modelname{} with SOTA pre-training techniques, including 4 vision-only SSL methods (VP) (\textbf{MAE}~\cite{he2022masked}, \textbf{Hi-End-MAE}~\cite{tang2025hi}, \textbf{VoCo-v1}~\cite{wu2024voco},  \textbf{VoCo}~\cite{wu2025large}) and 4 VLP methods (\textbf{CLIP}~\cite{radford2021learning}, \textbf{SimCroP}~\cite{wang2025simcrop}, \textbf{CT-CLIP}~\cite{Hamamci2026Generalist},  \textbf{Merlin}~\cite{blankemeier2026merlin}). For downstream classification tasks, we performed linear probing using 10\% and 100\% of the training data, with only the linear classifier tuned. For segmentation tasks, we evaluated models under head probing and UNETR-based full fine-tuning settings (Sec.~\ref{sec:downstream_transfer}). During head probing, all compared baselines followed their original designs: VoCo-v1 and VoCo used concatenated multi-layer features, while the others used final-layer features. During full fine-tuning, as done in~\cite{wang2025simcrop,wu2024voco}, all baselines employed UNETR as the decoder. 

\begin{figure}[t]
\centering
\includegraphics[width=0.99\columnwidth]{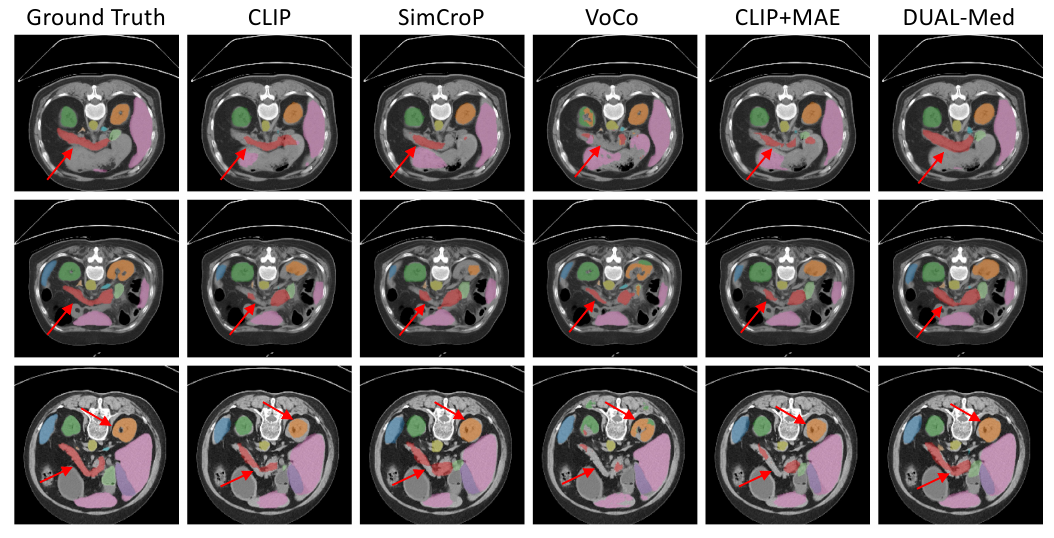}
\caption{Qualitative comparison of \modelname{} and representative baselines for segmentation head probing on AMOS. Results for additional methods are presented in Sec. B of supp..}
\label{fig:sample_seg}
\vspace{-5pt}
\end{figure}

As shown in Tab.~\ref{tab:SOTA}, \modelname{} outperforms prior SOTAs across multiple tasks, with particularly large gains in segmentation head probing. For example, it improves CT-RATE zero-shot classification AUC by 2.15\% and AMOS head probing Dice by 6.85\%. Qualitative segmentation results in Fig.~\ref{fig:sample_seg} further support these quantitative findings. Performance differences among methods are smaller under full fine-tuning than under head probing, potentially because encoder updates and a complex decoder reduce the impact of pre-trained encoder quality on downstream performance. Note that head probing more directly assesses pretrained representations~\cite{wang2022semantic} and serves as the primary evaluation protocol in several prior works~\cite{maninis2025tips,cao2026tipsv2}. 



In addition, we observe that several VP methods outperform VLP methods in segmentation head probing (\eg, VoCo \vs~CLIP: 57.07\% \vs~48.46\% Dice on TotalSeg++), but they can not support text-based zero-shot classification and perform worse in linear-probed classification (\eg, VoCo \vs~CLIP: 70.35\% \vs~75.78\% AUC with 10\% CT-RATE). These results suggest limitations of these methods in global-local representation learning. In contrast, \modelname{} addresses this gap by dynamic hierarchical representation learning, yielding superior performance on various tasks. Additional Dice scores for individual anatomical structures are reported in Sec.~B of supp..




\begin{table}[tb]
  \centering
    \caption{Results of models using ViT-L/14 as the image encoder. Complete results on all datasets are provided in Sec. B of supp..}
  \resizebox{0.99\columnwidth}{!}{\begin{tabular}{p{21mm}P{10mm}P{14mm}P{14mm}P{14mm}P{16mm}}
    \hline
    Model & \#Param.   & AMOS \small\faSnowflake[regular] & AMOS \small\faFire* & Zero-shot & Clas. 10\% \\
    \hline
    CLIP$_L$ & 430.12   & 50.93 & 85.72 & 62.43 & 72.95 \\
   (CLIP+MAE)$_L$ & 449.04   & \underline{53.98} & \underline{86.75} & \underline{69.86} & \textbf{77.36} \\
    \rowcolor{gray!25}
    \modelname{}$_L$ & 467.26   & \textbf{67.09}  & \textbf{86.86} & \textbf{70.88}  & \underline{77.30} \\
    \hline
  \end{tabular}}
\label{tab:ablation_ViT_L}
  \vspace{-5pt}
\end{table}

\begin{figure}[t]
\centering
\includegraphics[width=0.80\columnwidth]{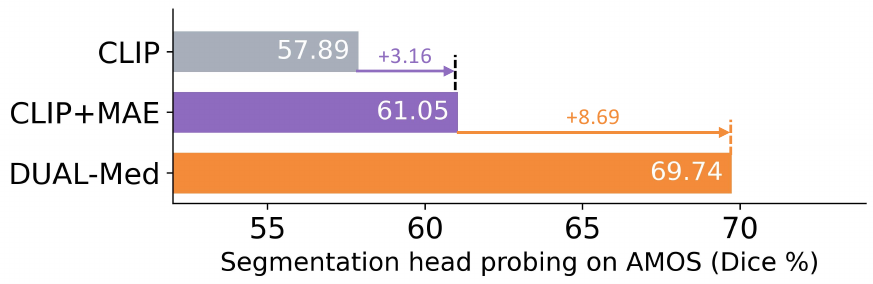}
\caption{Results of models pre-trained on CT-RATE. Complete results on all datasets can be found in Sec. B of supp..}
\label{fig:ctrate_pretrain}
\vspace{-5pt}
\end{figure}


\begin{table*}[tb]
  \centering
    \caption{Ablation study of \modelname{}. The baseline (1st row) is trained using only $\mathcal{L}_{itc}$. \cmark$^\dagger$ denotes that the H-MIM decoder reconstructs images using only features from the final encoder layer, reducing H-MIM to MAE-style reconstruction. FIX replaces DyLF with mean pooling across features from intermediate encoder layers during both pre-training and downstream segmentation.}
\resizebox{0.80\textwidth}{!}{\begin{tabular}{P{18mm}P{18mm}P{21mm}P{21mm}P{21mm}P{21mm}P{21mm}P{21mm}}
    \hline
    H-MIM & Layer    & \multicolumn{2}{c}{TotalSeg++ Seg.} & \multicolumn{2}{c}{AMOS Seg.}  & CT-RATE   & CT-RATE \\
    ~ & Fusion    & \small\faSnowflake[regular]  & \faFire* & \small\faSnowflake[regular] & \faFire* & Zero-shot  & 10\% Clas. \\
    \hline
    \multicolumn{2}{c}{~}   & 48.46 & 87.80 & 59.36 & 87.54 & 66.84 & 75.78 \\
    \hline
    \cmark$^\dagger$ & ~   & 51.03 &  87.91 &  62.19 &  87.42 & \underline{68.20} & \textbf{76.73} \\
    \cmark & FIX   & \underline{54.39} & \underline{88.23} & \underline{66.64} & \underline{87.63} & 67.07 & 76.31 \\
    \rowcolor{gray!25}
    \cmark & DyLF  & \textbf{60.66}  & \textbf{88.50}   & \textbf{69.90}  & \textbf{87.64} & \textbf{68.99}  & \underline{76.69} \\
    \hline
  \end{tabular}}
\label{tab:ablation_mechanism}
  \vspace{-5pt}
\end{table*}

\subsection{Efficacy of CLIP-SSL Combinations}

To investigate the effect of combining vision-only SSL objectives with CLIP in the medical domain, we evaluated 3 representative objectives: local-global distillation from DINO (\textbf{DINO-LGD})~\cite{caron2021emerging}, masked token distillation from iBoT (\textbf{iBoT-MTD})~\cite{zhou2021image}, and masked image reconstruction from MAE (\textbf{MAE})~\cite{he2022masked}. In Tab.~\ref{tab:SSL}, CLIP+DINO-LGD and CLIP+iBoT-MTD underperform CLIP on some tasks. This contrasts with improvements reported in 2D natural images~\cite{naeem2024silc,maninis2025tips}, indicating the particular challenges in volumetric medical images. Although CLIP+MAE improves upon CLIP, \modelname{} substantially outperforms CLIP+MAE in segmentation head probing while maintaining comparable performance in linear-probed classification. Qualitative visualizations in Fig.~\ref{fig:sample_seg} further show that \modelname{} delineates anatomical structures more accurately than CLIP+MAE. Together, these observations demonstrate the limitations of direct CLIP-SSL combination strategies and support the efficacy of \modelname{} for global-local representation learning. Additional qualitative visualizations for all CLIP-SSL baselines and further analysis of loss optimization are provided in Sec. B of supp..

\begin{table}[t]
  \centering
    \caption{Ablation study of G-Reg in DyLF for DUAL-Med$_L$.}
  \resizebox{0.95\columnwidth}{!}{\begin{tabular}{p{44mm}P{22mm}P{22mm}}
    \hline
    Variant   & AMOS \small\faSnowflake[regular] & Zero-shot \\
    \hline
    w/o regularization   & 65.47 & 70.12 \\
    Layerwise regularization  &  66.41 & 68.89 \\
    Groupwise reg. (G-Reg)   &  \textbf{67.09} & \textbf{70.88} \\
    \hline
  \end{tabular}}
\label{tab:ablation_G-Reg}
\vspace{-5pt}
\end{table}

\begin{table}[t]
  \centering
    \caption{Ablation of layer-importance granularity in DyLF.}
  \resizebox{0.95\columnwidth}{!}{\begin{tabular}{p{40mm}P{24mm}P{24mm}}
    \hline
    Scoring Granularity & TotalSeg++ \small\faSnowflake[regular]   & AMOS \small\faSnowflake[regular] \\
    \hline
    Token-level & 59.11  & 67.73  \\
    Image-level (\modelname{}) & \textbf{60.66}  &  \textbf{69.90} \\
    \hline
  \end{tabular}}
\label{tab:ablation_gating}
\vspace{-5pt}
\end{table}

\begin{figure}[tb]
\centering
\includegraphics[width=0.85\columnwidth]{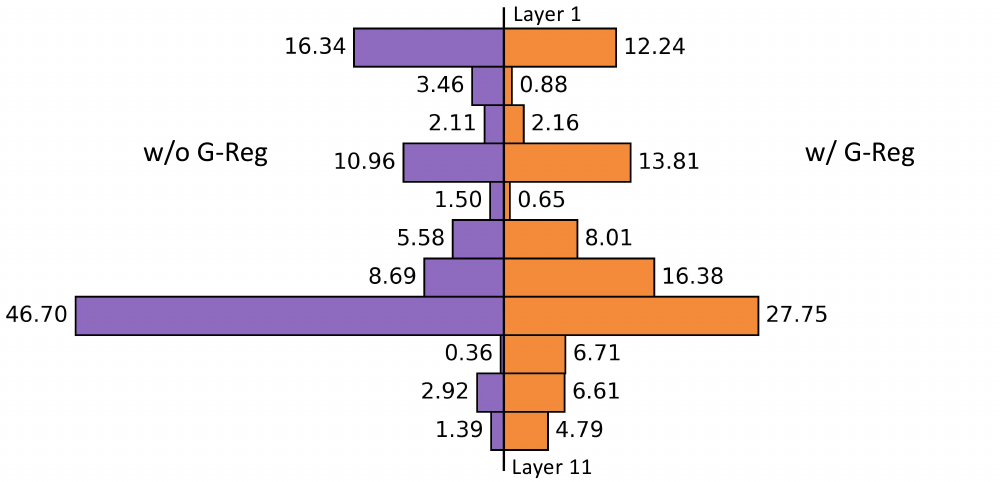}
\caption{\small DyLF layer importance weights (\%) w/ \vs~w/o G-Reg.}
\label{fig:score}
\vspace{-5pt}
\end{figure}



To assess \modelname{}'s scalability and robustness across pre-training data sources, we further evaluate three representative models under two settings: (1) scaling the vision backbone to ViT-L/14 (Tab.~\ref{tab:ablation_ViT_L}) and (2) pre-training on CT-RATE (Fig.~\ref{fig:ctrate_pretrain}). For \modelname{}$_L$ (the ViT-L/14 variant), we set $M=4$ to accommodate the deeper encoder. \modelname{} outperforms the other models on most tasks in both settings, demonstrating that its benefits persist with a larger backbone and extend to a different pre-training dataset.

\subsection{Ablation Study and Visualization}


\noindent\textbf{Efficacy of Key Model Components:} We ablated H-MIM and DyLF in Tab.~\ref{tab:ablation_mechanism}, using an ITC-only model, \ie, CLIP, as the baseline. Adding H-MIM$^{\dagger}$ improves performance in most settings, particularly segmentation head probing, suggesting its efficacy in learning fine-grained spatial information. Incorporating intermediate features via fixed-layer fusion (FIX), \ie, mean pooling across intermediate layers, further improves segmentation performance but decreases classification performance. This trade-off suggests that fixed-layer fusion may not adequately balance global semantic and fine-grained spatial representation learning. Replacing FIX with DyLF enables sample-adaptive hierarchical feature fusion and alleviates this issue, leading to stronger overall performance, \eg, increasing segmentation head probing Dice by 6.27\% on TotalSeg++.


In addition, we ablated G-Reg in DyLF. As shown in Tab.~\ref{tab:ablation_G-Reg}, either removing G-Reg or replacing it with layerwise regularization leads to a performance decrease, highlighting that balancing layer utilization at the group level is more effective than enforcing a strict balance across individual layers. The layer importance visualizations w/ and w/o G-Reg in Fig.~\ref{fig:score} further illustrate that G-Reg encourages feature utilization across layer groups while preserving flexibility in layer weighting within each group. Additional experiments examining DyLF's input-adaptive behavior, visualizations of intermediate-layer features, and the effect of pre-training epochs can be found in Sec. B of supp..

\begin{table}[tb]
  \centering
    \caption{Comparison of feature transfer strategies for segmentation head probing on AMOS. Columns indicate different pre-trained weights. FLF denotes fixed-layer fusion via mean pooling across all intermediate layers. FLF and DyLF use identical CA and head architectures but pass different features to CA (Fig.~\ref{fig:segmentation}). DyLF is randomly initialized at transfer for CLIP and CLIP+MAE, whereas DUAL-Med uses its pre-trained DyLF.}
  \resizebox{0.95\columnwidth}{!}{\begin{tabular}{p{30mm}P{18mm}P{18mm}P{18mm}}
    \hline
    Transfer Strategy & CLIP & CLIP+MAE & \modelname{}  \\
    \hline
    Final layer  &  59.36 & 62.19 & 61.78 \\
    FLF fusion  & 67.76 &  67.36 & 67.55 \\
    Frozen DyLF  & - &  -  & 69.90 \\
    Trainable DyLF  & 65.47 &  68.32 & \textbf{70.55} \\
    \hline
  \end{tabular}}
\label{tab:ablation_DyLF}
\vspace{-5pt}
\end{table}


\begin{figure}[tb]
\centering
\includegraphics[width=0.99\columnwidth]{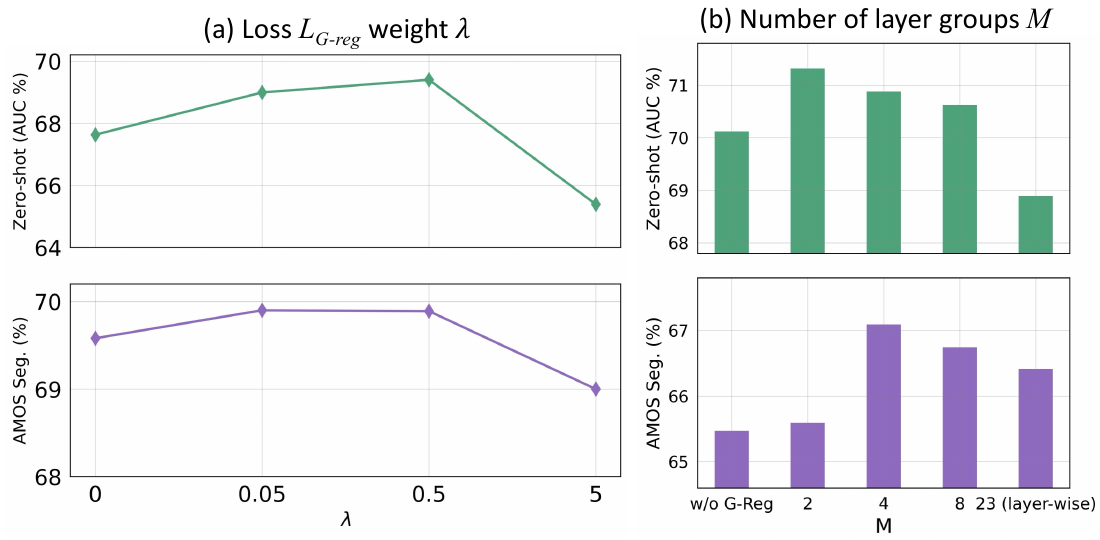}
\caption{Ablation study of G-Reg in \modelname{} for zero-shot and segmentation head probing. (a) Effect of the regularization weight $\lambda$. (b) Effect of \# layer groups $M$ on \modelname{}$_L$ ($M=23$ denotes layerwise regularization, and for this case $\delta$ was $0.04$).}
\label{fig:sensitivity_analysis}
\vspace{-5pt}
\end{figure}

\noindent\textbf{Ablation Study on DyLF:} To investigate multi-layer feature aggregation, we compared 3 feature transfer strategies: final-layer features alone, fixed all-layer fusion (FLF), and DyLF. In Tab.~\ref{tab:ablation_DyLF}, FLF improves upon the final-layer-only variant, suggesting that intermediate representations provide useful spatial cues for segmentation. For \modelname{}, DyLF further outperforms FLF, highlighting the benefit of our dynamic feature aggregation. In addition, \modelname{} outperforms CLIP and CLIP+MAE augmented with randomly initialized DyLF modules at downstream transfer, supporting the efficacy of our pre-training framework. Under final-layer and FLF transfer, \modelname{} performs similarly to these baselines, suggesting the value of transferring the pre-trained DyLF together with the encoder in \modelname{}. We also examine the granularity of layer importance estimation (Tab.~\ref{tab:ablation_gating}). The token-level variant removes average pooling over tokens (Eq.~\ref{eq:summary}) and predicts layer importance scores for each image token. Its lower performance suggests the effect of our image-level design.

\noindent\textbf{Ablation Study on G-Reg:} We analyzed G-Reg in DyLF by varying the regularization weight $\lambda$ and the number of layer groups $M$. In Fig.~\ref{fig:sensitivity_analysis}(a), \modelname{} remains robust to a wide range of $\lambda$ values, although excessively high or low values lead to performance degradation. Fig.~\ref{fig:sensitivity_analysis}(b) demonstrates that \modelname{}$_L$ with $M=4$ achieves strong overall performance across semantic and dense prediction tasks.



\begin{table}[t]
  \centering
  \caption{Ablation study on downstream segmentation tasks.}
  \resizebox{0.99\columnwidth}{!}{\begin{tabular}{p{25mm}P{19mm}P{19mm}P{16mm}P{16mm}}
    \hline
    Variant & TotalSeg. \small\faSnowflake[regular]  & TotalSeg. \faFire* & AMOS \small\faSnowflake[regular] & AMOS \faFire* \\
    \hline
    \multicolumn{5}{l}{\small\emph{(a) Head Probing}} \\
    Frozen DyLF & \textbf{60.66} & - & 69.90 & - \\
    Trainable DyLF & 60.38 & - & \textbf{70.55} & - \\
    \hline 
    \multicolumn{5}{l}{\small\emph{(b) UNETR-based Full Fine-tuning}} \\
    w/o DyLF-FCA  & - & 87.91 & - & 87.52 \\
    w/ DyLF-FCA & - & \textbf{88.50} & - & \textbf{87.64} \\
    \hline
  \end{tabular}}
\label{tab:ablation_gating_unetr}
  \vspace{-5pt}
\end{table}

\begin{figure}[!htbp]
\centering
\includegraphics[width=0.99\columnwidth]{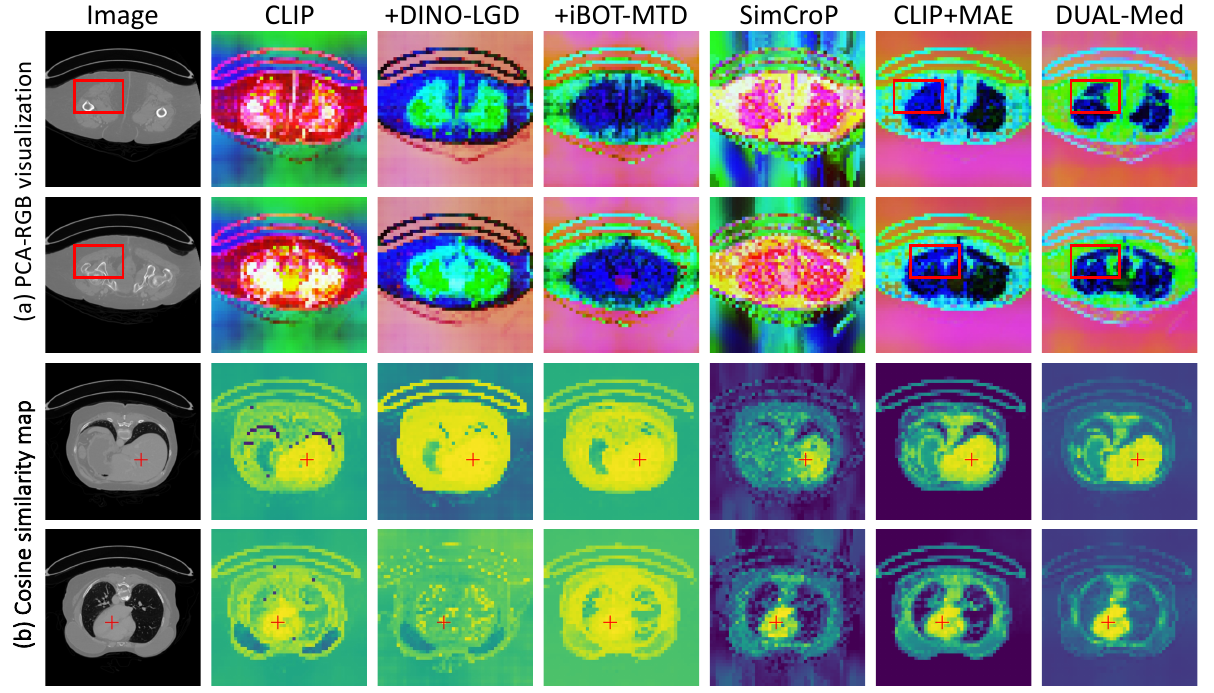}
\caption{Visualization of dense representations. (a) PCA-RGB maps, obtained via PCA~\cite{abdi2010principal} of dense features, with the first 3 components mapped to RGB. Different colors indicate feature variation rather than fixed semantic classes. (b) Cosine similarity between the reference patch (red cross) and all other patches; brighter yellow indicates higher similarity. For \modelname{}, we visualize $\mathbf{H}_F$. The input resolution is $640 \times 768 \times 768$.}
\label{fig:pca_sim}
\vspace{-5pt}
\end{figure}


\noindent\textbf{Transferability of DyLF to Downstream Segmentation:} We evaluated DyLF under two settings. i) \textit{Trainable \vs~frozen DyLF in head probing}. DyLF contains only 0.74M parameters, accounting for 0.3\% of the total parameters. As shown in Tab.~\ref{tab:ablation_gating_unetr}(a), frozen and trainable DyLF achieve similar performance, indicating that its learnt input-adaptive fusion transfers effectively to downstream segmentation. ii) \textit{/w \vs~/wo DyLF-FCA in full fine-tuning}. w/o DyLF-FCA uses the same UNETR decoder as the comparison models (Tab.~\ref{tab:SOTA}-\ref{tab:SSL}). Tab.~\ref{tab:ablation_gating_unetr}(b) illustrates that incorporating $\mathbf{H}_F$ through DyLF-FCA further improves performance, even though UNETR already integrates multi-layer features through skip connections.

\noindent\textbf{Qualitative Comparison of Dense Features:} We qualitatively compared patch-level features learnt by different models for samples from the Merlin dataset using PCA-RGB and cosine similarity maps~\cite{simeoni2025dinov3} (see Fig.~\ref{fig:pca_sim}). In the PCA-RGB maps, \modelname{} produces more spatially coherent representations, with sharper structural boundaries and less visual noise. Its cosine similarity maps also better distinguish different anatomical structures while preserving within-organ feature consistency. 


\section{Conclusion}
In conclusion, we are the first to explore dynamic hierarchical representations for global-local learning in 3D medical vision-language pre-training (VLP). We present \modelname{}, a unified VLP framework for 3D medical imaging, which proposes lightweight dynamic layer fusion (DyLF) and group-wise layer regularization to learn input-adaptive hierarchical spatial representations. We further design hierarchical masked image modeling to guide DyLF in capturing fine-grained local information, alongside contrastive language-image pre-training to retain global semantics. Experiments on multiple 3D CT datasets demonstrate \modelname{}'s superior performance, particularly in segmentation head probing, and validate the efficacy of its model components. \modelname{} offers a promising foundation for computer-aided clinical applications in 3D medical imaging. Future work will explore extensions to additional downstream tasks, \eg, report generation. Potential negative societal impacts are discussed in the supplement.

\newpage

\noindent \textbf{Ethics Statement:} This research complies with the ethic standards. The study makes use of multiple publicly available medical benchmarks and involves no direct recruitment of human participants. Data use and any future model sharing should respect the source datasets’ access and usage restrictions.


\noindent \textbf{LLM Usage Statement:}
Large language models (LLMs), including Codex, Claude Code, and ChatGPT, were used to improve language clarity and assist with code debugging. All scientific ideas, experimental designs, and interpretations of results were developed by the authors. The authors reviewed and verified all LLM-assisted revisions and code changes and take full responsibility for the manuscript.


{
    \small
    \bibliographystyle{ieeenat_fullname}
    \bibliography{main}

@String(CVPR= {IEEE Conf. Comput. Vis. Pattern Recog.})

@String(ICCV= {Int. Conf. Comput. Vis.})

@String(ECCV= {Eur. Conf. Comput. Vis.})

@String(NIPS= {Adv. Neural Inform. Process. Syst.})

@String(TIP  = {IEEE Trans. Image Process.})

@String(ICLR = {Int. Conf. Learn. Represent.})

@String(AAAI = {AAAI})

@String(CVPR  = {CVPR})

@String(ICCV  = {ICCV})

@String(ECCV  = {ECCV})

@String(NIPS  = {NeurIPS})

@String(TIP   = {IEEE TIP})

@String(ICLR  = {ICLR})

@article{abdi2010principal,
  title={Principal component analysis},
  author={Abdi, Herv{\'e} and Williams, Lynne J},
  journal={Wiley interdisciplinary reviews: computational statistics},
  year={2010},
  publisher={Wiley Online Library}
}

@article{agrawal2025pillar,
  title={{Pillar-0}: A new frontier for radiology foundation models},
  author={Agrawal, Kumar Krishna and Liu, Longchao and Lian, Long and Nercessian, Michael and Harguindeguy, Natalia and Wu, Yufu and Mikhael, Peter and Lin, Gigin and Sequist, Lecia V and Fintelmann, Florian and others},
  journal={arXiv preprint arXiv:2511.17803},
  year={2025}
}

@article{blankemeier2026merlin,
  title={Merlin: a computed tomography vision--language foundation model and dataset},
  author={Blankemeier, Louis and Kumar, Ashwin and Cohen, Joseph Paul and Liu, Jiaming and others},
  journal={Nature},
  year={2026},
  publisher={Nature Publishing Group UK London}
}

@inproceedings{boecking2022making,
  title={Making the most of text semantics to improve biomedical vision--language processing},
  author={Boecking, Benedikt and Usuyama, Naoto and Bannur, Shruthi and Castro, Daniel C and others},
  booktitle={European conference on computer vision (ECCV)},
  year={2022},
  organization={Springer}
}

@article{bolya2026perception,
  title={Perception encoder: The best visual embeddings are not at the output of the network},
  author={Bolya, Daniel and Huang, Po-Yao and Sun, Peize and Cho, Jang Hyun and others},
  journal={Advances in Neural Information Processing Systems (NIPS)},
  year={2026}
}

@inproceedings{cao2024bootstrapping,
  title={Bootstrapping chest {CT} image understanding by distilling knowledge from {X-Ray} expert models},
  author={Cao, Weiwei and Zhang, Jianpeng and Xia, Yingda and Mok, Tony CW and others},
  booktitle={IEEE/CVF Conference on Computer Vision and Pattern Recognition (CVPR)},
  year={2024}
}

@inproceedings{cao2025boosting,
  title={Boosting vision semantic density with anatomy normality modeling for medical vision-language pre-training},
  author={Cao, Weiwei and Zhang, Jianpeng and Shui, Zhongyi and Wang, Sinuo and others},
  booktitle={IEEE/CVF International Conference on Computer Vision (ICCV)},
  year={2025}
}

@InProceedings{cao2026tipsv2,
    author={Cao, Bingyi and Chen, Koert and Maninis, Kevis-Kokitsi and Chen, Kaifeng and others},
    title     = {{TIPSv2}: Advancing Vision-Language Pretraining with Enhanced Patch-Text Alignment},
    booktitle = {Proceedings of the IEEE/CVF Conference on Computer Vision and Pattern Recognition (CVPR)},
    year      = {2026},
}

@inproceedings{caron2021emerging,
  title={Emerging properties in self-supervised vision transformers},
  author={Caron, Mathilde and Touvron, Hugo and Mairal, Julien and others},
  booktitle={IEEE/CVF International Conference on Computer Vision (ICCV)},
  year={2021}
}

@inproceedings{chen2020simple,
  title={A simple framework for contrastive learning of visual representations},
  author={Chen, Ting and Kornblith, Simon and Norouzi, Mohammad and Hinton, Geoffrey},
  booktitle={International conference on machine learning (ICML)},
  year={2020},
  organization={PmLR}
}

@inproceedings{cheng2022masked,
  title={Masked-attention mask transformer for universal image segmentation},
  author={Cheng, Bowen and Misra, Ishan and Schwing, Alexander G and Kirillov, Alexander and Girdhar, Rohit},
  booktitle={IEEE/CVF Conference on Computer Vision and Pattern Recognition (CVPR)},
  year={2022}
}

@inproceedings{claessens2026scaling,
  title={Scaling self-supervised and cross-modal pretraining for volumetric {CT} transformers},
  author={Claessens, Cris and Viviers, Christiaan and D'Amicantonio, Giacomo and others},
  booktitle={IEEE/CVF Conference on Computer Vision and Pattern Recognition (CVPR)},
  year={2026}
}

@inproceedings{devlin2019bert,
  title={{BERT}: Pre-training of deep bidirectional transformers for language understanding},
  author={Devlin, Jacob and Chang, Ming-Wei and Lee, Kenton and Toutanova, Kristina},
  booktitle={Proceedings of the 2019 conference of the North American chapter of the association for computational linguistics: human language technologies},
  year={2019}
}

@inproceedings{dosovitskiyimage,
  title={An Image is Worth 16x16 Words: Transformers for Image Recognition at Scale},
  author={Dosovitskiy, Alexey and Beyer, Lucas and Kolesnikov, Alexander and Weissenborn, Dirk and others},
  year={2020},
  booktitle={International Conference on Learning Representations (ICLR)}
}

@article{fernandez2023deep,
  title={Deep learning in radiology: ethics of data and on the value of algorithm transparency, interpretability and explainability},
  author={Fernandez-Quilez, Alvaro},
  journal={AI and Ethics},
  year={2023},
  publisher={Springer}
}

@article{gao2022mcmae,
  title={{MCMAE}: Masked convolution meets masked autoencoders},
  author={Gao, Peng and Ma, Teli and Li, Hongsheng and Lin, Ziyi and Dai, Jifeng and Qiao, Yu},
  journal={Advances in Neural Information Processing Systems (NIPS)},
  year={2022}
}

@article{guo2024towards,
  title={Towards a Comprehensive, Efficient and Promptable Anatomic Structure Segmentation Model using {3D} Whole-body {CT} Scans},
  author={Guo, Heng and Zhang, Jianfeng and Huang, Jiaxing and Mok, Tony CW and others},
  journal={arXiv e-prints},
  year={2024}
}

@inproceedings{guo2025towards,
  title={Towards a comprehensive, efficient and promptable anatomic structure segmentation model using {3D} whole-body {CT} scans},
  author={Guo, Heng and Zhang, Jianfeng and Huang, Jiaxing and Mok, Tony CW and Guo, Dazhou and Yan, Ke and Lu, Le and Jin, Dakai and Xu, Minfeng},
  booktitle={Proceedings of the AAAI Conference on Artificial Intelligence (AAAI)},
  year={2025}
}

@article{gui2024survey,
  title={A survey on self-supervised learning: Algorithms, applications, and future trends},
  author={Gui, Jie and Chen, Tuo and Zhang, Jing and Cao, Qiong and Sun, Zhenan and Luo, Hao and Tao, Dacheng},
  journal={IEEE Transactions on Pattern Analysis and Machine Intelligence (TPAMI)},
  year={2024},
  publisher={IEEE}
}

@article{Hamamci2026Generalist,
  author  = {Hamamci, Ibrahim Ethem and Er, Selim and Wang, C. and others},
  title   = {Generalist foundation models from a multimodal dataset for {3D} computed tomography},
  journal = {Nature Biomedical Engineering},
  year    = {2026},
}

@inproceedings{hatamizadeh2022unetr,
  title={{UNETR}: Transformers for {3D} medical image segmentation},
  author={Hatamizadeh, Ali and Tang, Yucheng and Nath, Vishwesh and Yang, Dong and others},
  booktitle={IEEE/CVF winter conference on applications of computer vision (WACV)},
  year={2022}
}

@inproceedings{he2022masked,
  title={Masked autoencoders are scalable vision learners},
  author={He, Kaiming and Chen, Xinlei and Xie, Saining and Li, Yanghao and Doll{\'a}r, Piotr and Girshick, Ross},
  booktitle={IEEE/CVF Conference on Computer Vision and Pattern Recognition (CVPR)},
  year={2022}
}

@inproceedings{he2024unified,
  title={Unified medical image pre-training in language-guided common semantic space},
  author={He, Xiaoxuan and Yang, Yifan and Jiang, Xinyang and Luo, Xufang and Hu, Haoji and others},
  booktitle={European Conference on Computer Vision (ECCV)},
  year={2024},
  organization={Springer}
}

@article{hricak2021medical,
  title={Medical imaging and nuclear medicine: a Lancet Oncology Commission},
  author={Hricak, Hedvig and Abdel-Wahab, May and Atun, Rifat and Lette, Miriam Mikhail and others},
  journal={The Lancet Oncology},
  year={2021},
  publisher={Elsevier}
}

@article{ji2022amos,
  title={{AMOS}: A large-scale abdominal multi-organ benchmark for versatile medical image segmentation},
  author={Ji, Yuanfeng and Bai, Haotian and Ge, Chongjian and Yang, Jie and Zhu, Ye and others},
  journal={Advances in Neural Information Processing Systems (NIPS)},
  year={2022}
}

@book{kalender2011computed,
  title={Computed tomography: fundamentals, system technology, image quality, applications},
  author={Kalender, Willi A},
  year={2011},
  publisher={John Wiley \& Sons}
}

@inproceedings{khirodkar2024sapiens,
  title={Sapiens: Foundation for human vision models},
  author={Khirodkar, Rawal and Bagautdinov, Timur and Martinez, Julieta and others},
  booktitle={European Conference on Computer Vision (ECCV)},
  year={2024},
  organization={Springer}
}

@article{kumar2025comprehensive,
  title={A comprehensive review of machine learning for heart disease prediction: challenges, trends, ethical considerations, and future directions},
  author={Kumar, Raman and Garg, Sarvesh and Kaur, Rupinder and Johar, MGM and Singh, Sehijpal and Menon, Soumya V and Kumar, Pulkit and Hadi, Ali Mohammed and Hasson, Shams Abbass and Lozanovi{\'c}, Jasmina},
  journal={Frontiers in artificial intelligence},
  year={2025},
  publisher={Frontiers Media SA}
}

@inproceedings{lei2026versatile,
  title={Versatile Vision-Language Model for {3D} Computed Tomography},
  author={Lei, Jiayu and Fan, Ziqing and Zhang, Yanyong and Xie, Weidi and Zhang, Ya and Wang, Yanfeng},
  booktitle={AAAI Conference on Artificial Intelligence (AAAI)},
  year={2026}
}

@article{liu2024g2d,
  title={{G2D}: From global to dense radiography representation learning via vision-language pre-training},
  author={Liu, Che and Ouyang, Cheng and Cheng, Sibo and Shah, Anand and others},
  journal={Advances in Neural Information Processing Systems (NIPS)},
  year={2024}
}

@inproceedings{liu2024glid,
  title={{GLID}: Pre-training a generalist encoder-decoder vision model},
  author={Liu, Jihao and Zheng, Jinliang and Liu, Yu and Li, Hongsheng},
  booktitle={IEEE/CVF Conference on Computer Vision and Pattern Recognition (CVPR)},
  year={2024}
}

@inproceedings{loshchilovdecoupled,
  title={Decoupled Weight Decay Regularization},
  author={Loshchilov, Ilya and Hutter, Frank},
  booktitle={International Conference on Learning Representations (ICLR)},
  year={2019},
}

@inproceedings{luo2025rethinking,
  title={Rethinking {U-Net}: Task-adaptive mixture of skip connections for enhanced medical image segmentation},
  author={Luo, Zichen and Zhu, Xinshan and Zhang, Lan and Sun, Biao},
  booktitle={AAAI Conference on Artificial Intelligence (AAAI)},
  year={2025}
}

@inproceedings{maninis2025tips,
  title={{TIPS}: Text-image pretraining with spatial awareness},
  author={Maninis, Kevis-Kokitsi and Chen, Kaifeng and Ghosh, Soham and Karpur, Arjun and others},
  booktitle={International Conference on Learning Representations (ICLR)},
  year={2025}
}

@inproceedings{naeem2024silc,
  title={{SILC}: Improving vision language pretraining with self-distillation},
  author={Naeem, Muhammad Ferjad and Xian, Yongqin and Zhai, Xiaohua and others},
  booktitle={European Conference on Computer Vision(ECCV)},
  year={2024},
  organization={Springer}
}

@inproceedings{oktay2018attention,
  title     = {{Attention U-Net}: Learning Where to Look for the Pancreas},
  author    = {Oktay, Ozan and Schlemper, Jo and Le Folgoc, Loic and others},
  booktitle = {Medical Imaging with Deep Learning},
  year      = {2018},
}

@article{oord2018representation,
  title={Representation learning with contrastive predictive coding},
  author={Oord, Aaron van den and Li, Yazhe and Vinyals, Oriol},
  journal={arXiv preprint arXiv:1807.03748},
  year={2018}
}

@article{pinto2023artificial,
  title={How artificial intelligence is shaping medical imaging technology: a survey of innovations and applications},
  author={Pinto-Coelho, Lu{\'\i}s},
  journal={Bioengineering},
  year={2023},
  publisher={MDPI}
}

@InProceedings{radford2021learning,
  title = 	 {Learning Transferable Visual Models From Natural Language Supervision},
  author =       {Radford, Alec and Kim, Jong Wook and Hallacy, Chris and Ramesh, Aditya and Goh, Gabriel and others},
  booktitle = 	 {Proceedings of the 38th International Conference on Machine Learning (ICML)},
  year = 	 {2021},
  publisher =    {PMLR},
}

@inproceedings{ronneberger2015unet,
  title={{U-Net}: Convolutional networks for biomedical image segmentation},
  author={Ronneberger, Olaf and others},
  booktitle={International Conference on Medical image computing and computer-assisted intervention (MICCAI)},
  year={2015},
  organization={Springer}
}

@inproceedings{shazeer2017outrageously,
  title     = {Outrageously Large Neural Networks: The Sparsely-Gated Mixture-of-Experts Layer},
  author={Shazeer, Noam and Mirhoseini, Azalia and Maziarz, Krzysztof and Davis, Andy and Le, Quoc and Hinton, Geoffrey and Dean, Jeff},
  booktitle = {International Conference on Learning Representations (ICLR)},
  year      = {2017},
}

@article{shen2017deep,
  title={Deep learning in medical image analysis},
  author={Shen, Dinggang and Wu, Guorong and Suk, Heung-Il},
  journal={Annual review of biomedical engineering},
  year={2017},
  publisher={Annual Reviews}
}

@InProceedings{shi2026disease,
  title = 	 {Disease-Centric Vision-Language Pretraining with Hybrid Visual Encoding for 3{D} Computed Tomography},
  author =       {Shi, Bowen and Cao, Weiwei and Yuan, Ruifeng and Chang, Wanxing and Dai, Wenrui and Xiong, Hongkai and Zhang, Ling and Zhang, Jianpeng},
  booktitle = 	 {Proceedings of the 43rd International Conference on Machine Learning (ICML)},
  year = 	 {2026},
  publisher =    {PMLR},
}

@inproceedings{shui2025large,
  title={Large-scale and fine-grained vision-language pre-training for enhanced {CT} image understanding},
  author={Shui, Zhongyi and Zhang, Jianpeng and Cao, Weiwei and Wang, Sinuo and Guo, Ruizhe and Lu, Le and Yang, Lin and others},
  booktitle={International Conference on Learning Representations (ICLR)},
  year={2025}
}

@article{simeoni2025dinov3,
  title={{DINOv3}},
  author={Sim{\'e}oni, Oriane and Vo, Huy V and Seitzer, Maximilian and Baldassarre, Federico and Oquab, Maxime and others},
  journal={arXiv preprint arXiv:2508.10104},
  year={2025}
}

@article{singh20203d,
  title={{3D} deep learning on medical images: a review},
  author={Singh, Satya P and Wang, Lipo and Gupta, Sukrit and Goli, Haveesh and others},
  journal={Sensors},
  year={2020},
  publisher={MDPI}
}

@inproceedings{tang2022self,
  title={Self-supervised pre-training of swin transformers for {3D} medical image analysis},
  author={Tang, Yucheng and Yang, Dong and Li, Wenqi and Roth, Holger R and Landman, Bennett and Xu, Daguang and Nath, Vishwesh and Hatamizadeh, Ali},
  booktitle={IEEE/CVF Conference on Computer Vision and Pattern Recognition (CVPR)},
  year={2022}
}

@article{tang2025hi,
  title={{Hi-End-MAE}: Hierarchical encoder-driven masked autoencoders are stronger vision learners for medical image segmentation},
  author={Tang, Fenghe and Yao, Qingsong and Ma, Wenxin and Wu, Chenxu and Jiang, Zihang and Zhou, S Kevin},
  journal={Medical Image Analysis},
  year={2025},
  publisher={Elsevier}
}

@article{tschannen2025siglip,
  title={{SigLIP 2}: Multilingual vision-language encoders with improved semantic understanding, localization, and dense features},
  author={Tschannen, Michael and Gritsenko, Alexey and Wang, Xiao and Naeem, Muhammad Ferjad and others},
  journal={arXiv preprint arXiv:2502.14786},
  year={2025}
}

@article{uelwer2025survey,
  title={A survey on self-supervised methods for visual representation learning},
  author={Uelwer, Tobias and Robine, Jan and Wagner, Stefan Sylvius and H{\"o}ftmann, Marc and others},
  journal={Machine Learning},
  year={2025},
  publisher={Springer}
}

@article{wald2025comprehensive,
  title={Comprehensive language-image pre-training for {3D} medical image understanding},
  author={Wald, Tassilo and Hamamci, Ibrahim Ethem and Gao, Yuan and Bond-Taylor, Sam and others},
  journal={arXiv preprint arXiv:2510.15042},
  year={2025}
}

@inproceedings{wang2022medclip,
  title={{MedCLIP}: Contrastive learning from unpaired medical images and text},
  author={Wang, Zifeng and Wu, Zhenbang and Agarwal, Dinesh and Sun, Jimeng},
  booktitle={Conference on Empirical Methods in Natural Language Processing (EMNLP)},
  year={2022}
}

@inproceedings{wang2022semantic,
  title={Semantic-aware auto-encoders for self-supervised representation learning},
  author={Wang, Guangrun and Tang, Yansong and Lin, Liang and Torr, Philip HS},
  booktitle={2022 IEEE/CVF Conference on Computer Vision and Pattern Recognition (CVPR)},
  year={2022},
  organization={IEEE}
}

@inproceedings{wang2022uctransnet,
  title={{UCTransNet}: rethinking the skip connections in {U-Net} from a channel-wise perspective with transformer},
  author={Wang, Haonan and Cao, Peng and Wang, Jiaqi and Zaiane, Osmar R},
  booktitle={AAAI Conference on Artificial Intelligence (AAAI)},
  year={2022}
}

@article{wang2024narrowing,
  title={Narrowing the semantic gaps in {U-Net} with learnable skip connections: The case of medical image segmentation},
  author={Wang, Haonan and Cao, Peng and Yang, Jinzhu and Zaiane, Osmar},
  journal={Neural Networks},
  year={2024},
  publisher={Elsevier}
}

@inproceedings{wang2025simcrop,
  title={{SimCroP}: Radiograph Representation Learning with Similarity-Driven Cross-Granularity Pre-training},
  author={Wang, Rongsheng and Tang, Fenghe and Yao, Qingsong and Yan, Rui and Zhang, Xu and others},
  booktitle={International Conference on Medical image computing and computer-assisted intervention (MICCAI)},
  year={2025},
  organization={Springer}
}

@article{wasserthal2023totalsegmentator,
  title={{TotalSegmentator}: robust segmentation of 104 anatomic structures in {CT} images},
  author={Wasserthal, Jakob and Breit, Hanns-Christian and Meyer, Manfred T and others},
  journal={Radiology: Artificial Intelligence},
  year={2023},
  publisher={Radiological Society of North America}
}

@inproceedings{wu2023medklip,
  title={{MedKLIP}: Medical knowledge enhanced language-image pre-training for {X-Ray} diagnosis},
  author={Wu, Chaoyi and Zhang, Xiaoman and Zhang, Ya and Wang, Yanfeng and Xie, Weidi},
  booktitle={IEEE/CVF International Conference on Computer Vision (ICCV)},
  year={2023}
}

@inproceedings{wu2024voco,
  title={{VoCo}: A simple-yet-effective volume contrastive learning framework for {3D} medical image analysis},
  author={Wu, Linshan and others},
  booktitle={IEEE/CVF Conference on Computer Vision and Pattern Recognition (CVPR)},
  year={2024}
}

@article{wu2025large,
  title={Large-scale {3D} medical image pre-training with geometric context priors},
  author={Wu, Linshan and others},
  journal={IEEE transactions on pattern analysis and machine intelligence (TPAMI)},
  year={2025},
  publisher={IEEE}
}

@article{zhang2026expert,
  title={An expert-level generalist {AI} for abdominal {CT} diagnosis},
  author={Zhang, Qi and Zhang, Jianpeng and Cao, Weiwei and Lu, Zilin and Chang, Wanxing and Ding, Haonan and Chen, Cao and Li, Zhi and Xue, Xing and Wang, Sinuo and others},
  journal={Science},
  year={2026},
  publisher={American Association for the Advancement of Science}
}

@inproceedings{zhang2026fane,
  title={{FaNe}: Towards Fine-Grained Cross-Modal Contrast with False-Negative Reduction and Text-Conditioned Sparse Attention},
  author={Zhang, Peng and Lai, Zhihui and Chen, Wenting and Wu, Xu and Kong, Heng},
  booktitle={Proceedings of the AAAI Conference on Artificial Intelligence (AAAI)},
  year={2026}
}

@article{zhao2025clip,
  title={{CLIP} in medical imaging: A survey},
  author={Zhao, Zihao and Liu, Yuxiao and Wu, Han and Wang, Mei and Li, Yonghao and Wang, Sheng and others},
  journal={Medical Image Analysis},
  year={2025},
  publisher={Elsevier}
}

@article{zhao2026towards,
  title={Towards Scalable Language-Image Pre-training for {3D} Medical Imaging},
  author={Zhao, Chenhui and Lyu, Yiwei and Chowdury, Asadur and Harake, Edward and Kondepudi, Akhil and Rao, Akshay and Hou, Xinhai and Lee, Honglak and Hollon, Todd},
  journal={Transactions on Machine Learning Research (TMLR)},
  year={2026},
}

@inproceedings{zhou2017deep,
  title={Deep supervision for pancreatic cyst segmentation in abdominal {CT} scans},
  author={Zhou, Yuyin and Xie, Lingxi and Fishman, Elliot K and Yuille, Alan L},
  booktitle={International conference on medical image computing and computer-assisted intervention (MICCAI)},
  year={2017},
  organization={Springer}
}

@article{zhou2019high,
  title={High-resolution encoder--decoder networks for low-contrast medical image segmentation},
  author={Zhou, Sihang and Nie, Dong and Adeli, Ehsan and Yin, Jianping and Lian, Jun and Shen, Dinggang},
  journal={IEEE Transactions on Image Processing (TIP)},
  year={2019},
  publisher={IEEE}
}

@inproceedings{zhou2021image,
  title={Image {BERT} Pre-training with Online Tokenizer},
  author={Zhou, Jinghao and Wei, Chen and Wang, Huiyu and Shen, Wei and Xie, Cihang and Yuille, Alan and Kong, Tao},
  booktitle={International Conference on Learning Representations (ICLR)},
  year={2021},
}
}


\newpage

\setcounter{section}{0}
\setcounter{subsection}{0}
\setcounter{subsubsection}{0}
\setcounter{figure}{0}
\setcounter{table}{0}
\setcounter{equation}{0}

\renewcommand{\thesection}{\Alph{section}}
\renewcommand{\thesubsection}{\thesection.\arabic{subsection}}
\renewcommand{\thesubsubsection}{\thesubsection.\alph{subsubsection}}

\renewcommand{\thefigure}{S\arabic{figure}}
\renewcommand{\theequation}{S\arabic{equation}}
\renewcommand{\thetable}{S\arabic{table}}




\noindent\textbf{Potential Negative Societal Impacts:} \modelname{}, which aims to improve transferable representations for 3D medical image analysis, may inherit biases present in the training data. For example, Merlin, a widely used publicly available dataset for medical VLP, was developed using a cohort in which 47.27\% of patients self-identified as non-Hispanic White and 5.20\% as Black~\cite{blankemeier2026merlin}. Previous studies have found that deep learning models can learn spurious associations between disease labels and demographic characteristics, potentially compromising generalization across populations~\cite{fernandez2023deep,kumar2025comprehensive}. Therefore, further research and deployment based on this
model should take into account this issue, along with potential solutions to
address biases.

\section{Dataset and Implementation Details}
\subsection{Detailed Data Description}
For pre-training, we used the Merlin dataset~\cite{blankemeier2026merlin}, a publicly available dataset containing 25,367 3D abdominal CT scans paired with radiology reports. For downstream evaluation, as summarized in Tab.~\ref{tab:dataset}, we employed 3 publicly available medical imaging datasets, including CT-RATE~\cite{Hamamci2026Generalist}, TotalSeg++~\cite{guo2024towards}, and AMOS~\cite{ji2022amos}. 

CT-RATE is a 3D chest CT dataset, in which each volume is annotated with 18 abnormalities (detailed label definitions are provided in the original paper). Since CT-RATE also contains paired radiology reports, we additionally used it for pre-training and report the corresponding results in Fig. 5 of the manuscript and Tab.~\ref{tab:ctrate_pretrain_complete}. TotalSeg++ is an extension of TotalSeg~\cite{wasserthal2023totalsegmentator}, which provides voxel-level annotations for 105 anatomical structures in 3D CT scans. TotalSeg++ includes 3 additional anatomical structures, \ie, skeletal muscle, visceral fat, and subcutaneous fat, resulting in a total of 108 structures. AMOS is a multi-organ segmentation dataset containing annotations for 15 organs in 3D abdominal CT scans.

\begin{table}[tb]
  \centering
  \resizebox{0.99\columnwidth}{!}{\begin{tabular}{p{14mm}P{36mm}P{10mm}P{10mm}P{10mm}P{10mm}}
    \hline
    Dataset &   Task & \#Train & \#Val & \#Test & \#Class \\
    \hline
    \multirow{2}{*}{CT-RATE} & Zero-shot classification & - & - & 3,039 & 18 \\
    ~ & Fine-tuned classification & 47,143 & 3,039 & 3,039 & 18 \\
    TotalSeg++ & Multi-class segmentation & 911 & 228 & 65 & 108 \\
    AMOS & Multi-class segmentation & 200 & 100 & 200 & 16 \\
    \hline
  \end{tabular}}
  \caption{Summary of the 3 medical image datasets for downstream task evaluation.
  }
  \label{tab:dataset}
\end{table}

\begin{table}[tb]
  \centering
  \resizebox{0.99\columnwidth}{!}{\begin{tabular}{p{25mm}P{13mm}P{13mm}P{13mm}P{13mm}}
    \hline
    Dataset &  CT-RATE 10\% & CT-RATE 100\% & TotalSeg++ & AMOS \\
    \hline
    Learning rate & 3e-3 & 2e-3 & 1e-4 & 1e-4 \\
    weight decay & 1e-5 & 1e-5 & 1e-5 & 0.005 \\
    batch size/GPU & 16 & 16 & 1 & 1 \\
    \#GPUs & 4 & 4 & 2 & 2 \\
    warmup steps/epochs & 1500 steps & 1500 steps & 50 epochs & 50 epochs \\
    max steps/epochs & 8000 steps & 8000 steps & 500 epochs & 1000 epochs \\
    \hline
  \end{tabular}}
  \caption{Summary of training hyper-parameters for downstream task evaluation.
  }
  \label{tab:hyperparams}
\end{table}

\subsection{Implementation Details}
Following prior work~\cite{wang2025simcrop,wu2024voco}, we applied image augmentations, including random scaling, cropping, affine transformation, Gaussian smoothing, contrast adjustment, and intensity perturbation. For text augmentation, we used sentence-order shuffling. For zero-shot evaluation on CT-RATE, following CT-CLIP~\cite{Hamamci2026Generalist}, we leveraged two prompt templates, \ie, ``[abnormality] is present'' and ``[abnormality] is not present''.

\begin{table*}[tb]
  \centering
  \resizebox{1\textwidth}{!}{\begin{tabular}{p{30mm}P{14mm}P{16mm}P{18mm}P{18mm}P{18mm}P{18mm}P{18mm}P{18mm}P{18mm}}
    \hline
    Model & Vision & \small Pre-training   & \multicolumn{2}{c}{Segmentation} & \multicolumn{2}{c}{Segmentation} & Zero-shot  & \multicolumn{2}{c}{Classification} \\
    ~ & Backbone & \#Param.  & \multicolumn{2}{c}{TotalSeg++  Dice (\%) $\uparrow$}  & \multicolumn{2}{c}{AMOS  Dice (\%) $\uparrow$} & CT-RATE & \multicolumn{2}{c}{CT-RATE AUC (\%) $\uparrow$ } \\
    ~ & ~ & (M)   & \small\faSnowflake[regular]  & \faFire* & \small\faSnowflake[regular] & \faFire* & AUC (\%) $\uparrow$ & 10\% & 100\% \\
    \hline
    CLIP$_L$ & \multirow{3}{*}{ViT-L/14} & 430.12  & 40.48 & 87.03 & 50.93 & 85.72 & 62.43 & 72.95 & 74.51 \\
    (CLIP + MAE)$_L$ & ~  & 449.04  & \underline{42.19} & \underline{87.63} & \underline{53.98} & \underline{86.75} & \underline{69.86} & \textbf{77.36} & \textbf{78.90} \\
    \rowcolor{gray!25}
    \modelname{}$_L$ & ~ & 467.26  & \textbf{55.94}
 & \textbf{87.96}  & \textbf{67.09}  & \textbf{86.86}  & \textbf{70.88}  & \underline{77.30} & \underline{78.86} \\
    \hline
  \end{tabular}}
  \caption{Results of models using ViT-L/14 as the image encoder. In addition to the results reported in Tab. 3 of the manuscript, we include CT-RATE classification results using 100\% training data and TotalSeg++ segmentation results.
  }
\label{tab:SSL_ViT_L_complete}
\end{table*}


\begin{table*}[tb]
  \centering
  \resizebox{1\textwidth}{!}{\begin{tabular}{p{30mm}P{14mm}P{16mm}P{18mm}P{18mm}P{18mm}P{18mm}P{18mm}P{18mm}P{18mm}}
    \hline
    Model & Vision & \small Pre-training   & \multicolumn{2}{c}{Segmentation} & \multicolumn{2}{c}{Segmentation} & Zero-shot  & \multicolumn{2}{c}{Classification} \\
    ~ & Backbone & \#Param.  & \multicolumn{2}{c}{TotalSeg++  Dice (\%) $\uparrow$}  & \multicolumn{2}{c}{AMOS  Dice (\%) $\uparrow$} & CT-RATE & \multicolumn{2}{c}{CT-RATE AUC (\%) $\uparrow$ } \\
    ~ & ~ & (M)   & \small\faSnowflake[regular]  & \faFire* & \small\faSnowflake[regular] & \faFire* & AUC (\%) $\uparrow$ & 10\% & 100\% \\
    \hline
    CLIP & \multirow{3}{*}{ViT-B/16} & 207.48  &  47.29 & 87.91 & 57.89 & \textbf{87.64} & \textbf{77.85} & 81.60 & 82.09 \\
    CLIP + MAE & ~  & 217.24   & \underline{49.41} & \underline{88.10} & \underline{61.05} & \underline{87.58} & 77.27 & \underline{81.63} & 82.26\\
    \rowcolor{gray!25}
    \modelname{} & ~ & 222.43   & \textbf{60.95}
 & \textbf{88.71}  & \textbf{69.74}  & \textbf{87.64} & \underline{77.69}  & \textbf{81.71} & \textbf{82.28}\\
    \hline
  \end{tabular}}
  \caption{Results of models pre-trained on CT-RATE. Besides the results shown in Fig. 5 of the manuscript, we also report CT-RATE classification, TotalSeg++ segmentation, and AMOS UNETR-based full fine-tuning results.
  }
\label{tab:ctrate_pretrain_complete}
\end{table*}

\begin{figure*}[!htbp]
\centering
\includegraphics[width=0.85\textwidth]{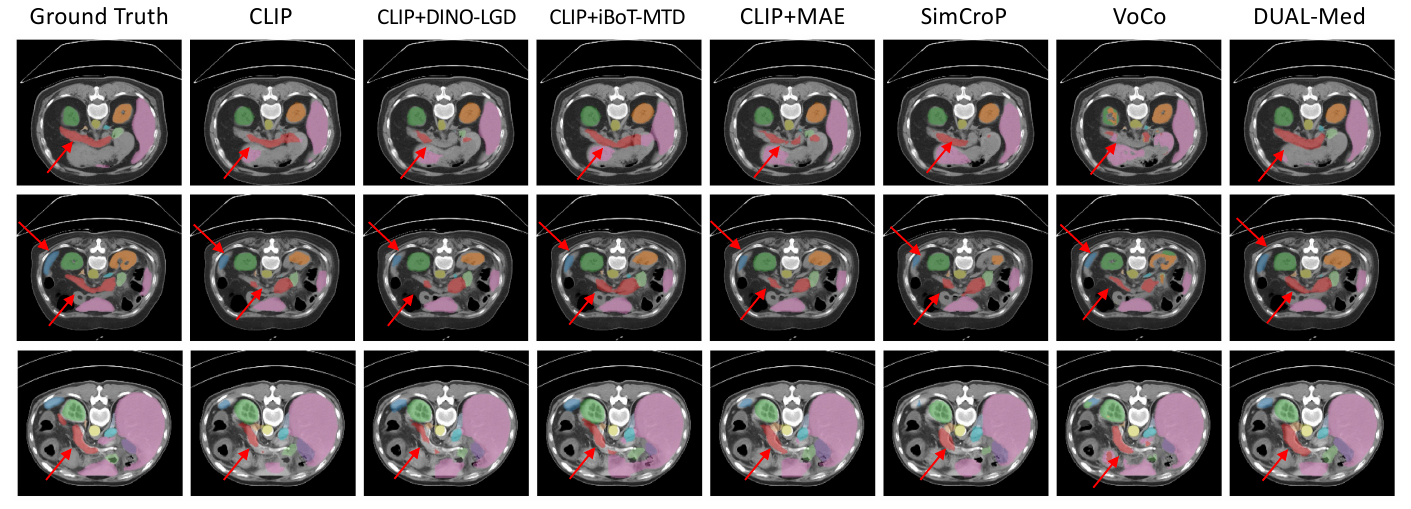}
\caption{Qualitative comparison of \modelname{} with representative baselines for segmentation head probing on AMOS. In addition to the results shown in Fig.~4 of the manuscript, we include results for CLIP+DINO-LGD and CLIP+iBOT-MTD.}
\label{fig:sample_seg_all}
\end{figure*}

\noindent\textbf{The Proposed \modelname{}:} Following standard ViT configurations~\cite{dosovitskiyimage}, we instantiated \modelname{} with two encoder variants, \ie, ViT-B/16 and ViT-L/14. For ViT-B/16, the encoder has 12 transformer blocks with a hidden dimension of 768 and 12 attention heads, while the corresponding decoder has 4 transformer blocks with a hidden dimension of 384 and 6 attention heads. For ViT-L/14, the encoder contains 24 transformer blocks with a hidden dimension of 1024 and 16 attention heads, while the corresponding decoder consists of 4 transformer blocks with a hidden dimension of 576 and 9 attention heads. The DyLF module was implemented as a lightweight MLP with two linear layers, with a hidden dimension of 256. The dimension of each layer descriptor was set to 64, while the shared feature space dimension used for $\mathcal{L}_{itc}$ was set to 1024.




 
We pre-trained both \modelname{} and \modelname{}$_{L}$ for 100 epochs. \modelname{} was trained on 8 NVIDIA H100 GPUs with a per-GPU batch size of 16, whereas \modelname{}$_{L}$ was trained on 16 NVIDIA H100 GPUs with a per-GPU batch size of 8. Pre-training took approximately 15 hours for \modelname{}. We used the AdamW optimizer~\cite{loshchilovdecoupled} with a peak learning rate of $1.5 \times 10^{-5}$. The learning rate was first linearly increased from 0 to the peak value over the first 1,000 warmup steps and then decayed according to a cosine schedule. For downstream evaluation, we followed the hyper-parameter settings in~\cite{wang2025simcrop,wu2025large}, as detailed in Tab.~\ref{tab:hyperparams}. All downstream models were also optimized using AdamW with linear warmup followed by cosine learning rate decay. All experiments were conducted on NVIDIA H100 GPUs.

\begin{figure*}[!htbp]
\centering
\includegraphics[width=0.85\textwidth]{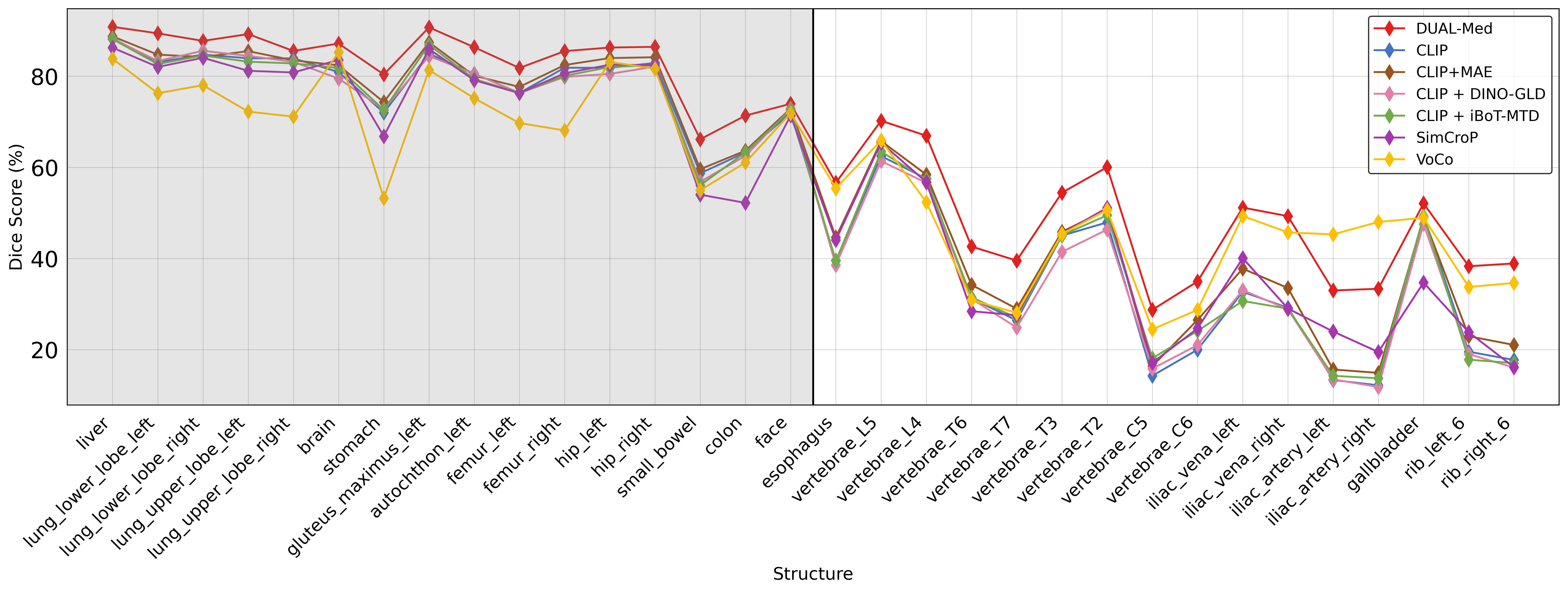}
\caption{Structure-wise comparison of Dice scores (\%) under segmentation head probing between \modelname{} and 4 representative approaches on TotalSeg++. The grey-shaded and unshaded regions correspond to 16 relatively large and 16 relatively small anatomical structures, respectively.}
\label{fig:per_structure}
\end{figure*}

\begin{figure}[tb]
\centering
\includegraphics[width=0.99\columnwidth]{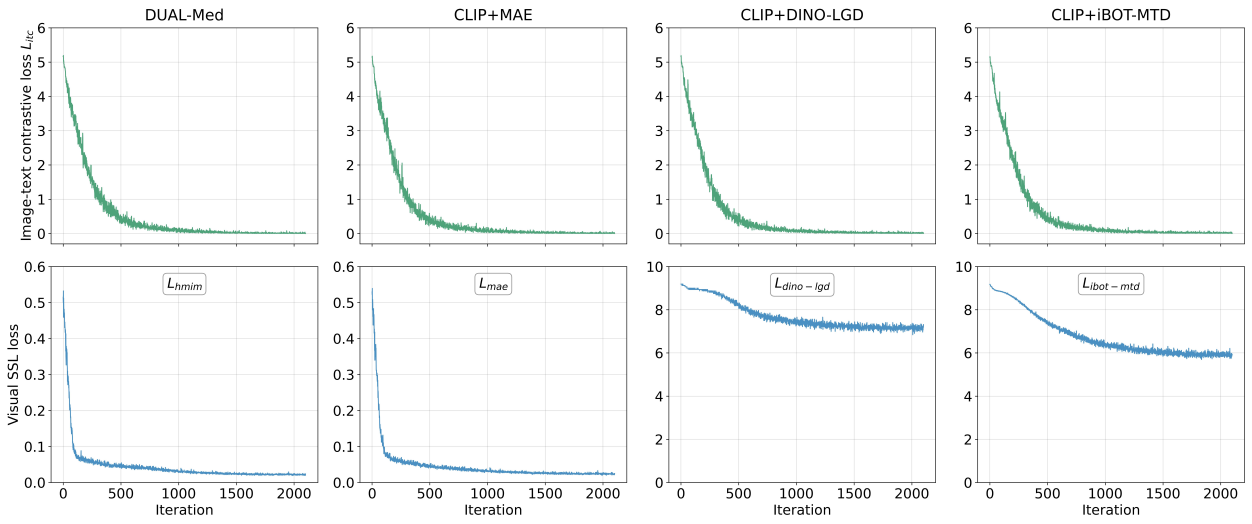}
\caption{Loss curves over training iterations for \modelname{} and CLIP-SSL baselines. From left to right, the columns correspond to \modelname{}, CLIP+MAE, CLIP+DINO-LGD, and CLIP+iBOT-MTD. The top and bottom rows show the image–text contrastive loss and the corresponding vision-only SSL loss, respectively.}
\label{fig:loss_analysis}
\end{figure}

\noindent\textbf{Compared Methods:} We compared \modelname{} with existing SOTA pre-training approaches, including 4 vision-only SSL pre-training (VP) methods (\textbf{MAE}~\cite{he2022masked}, \textbf{Hi-End-MAE}~\cite{tang2025hi}, \textbf{VoCo-v1}~\cite{wu2024voco} and \textbf{VoCo}~\cite{wu2025large}), as well as 4 VLP methods (\textbf{CLIP}~\cite{radford2021learning}, \textbf{SimCroP}~\cite{wang2025simcrop}, \textbf{CT-CLIP}~\cite{Hamamci2026Generalist}, and \textbf{Merlin}~\cite{blankemeier2026merlin}). In addition, we evaluated 3 representative vision-only SSL objectives combined with the CLIP loss: local-global distillation from DINO (\textbf{DINO-LGD})~\cite{caron2021emerging}, masked token distillation from iBoT (\textbf{iBoT-MTD})~\cite{zhou2021image}, and masked image reconstruction from MAE (\textbf{MAE})~\cite{he2022masked}. For the Merlin approach, since the authors provide model weights pre-trained on the Merlin dataset, we directly used the released model weights for downstream evaluation. For all other models, we reproduced them on the Merlin dataset. For a fair comparison, we followed the model hyper-parameter settings reported in their original papers while using the same training configurations as those used for \modelname{}.

\begin{figure}[tb]
\centering
\includegraphics[width=0.75\columnwidth]{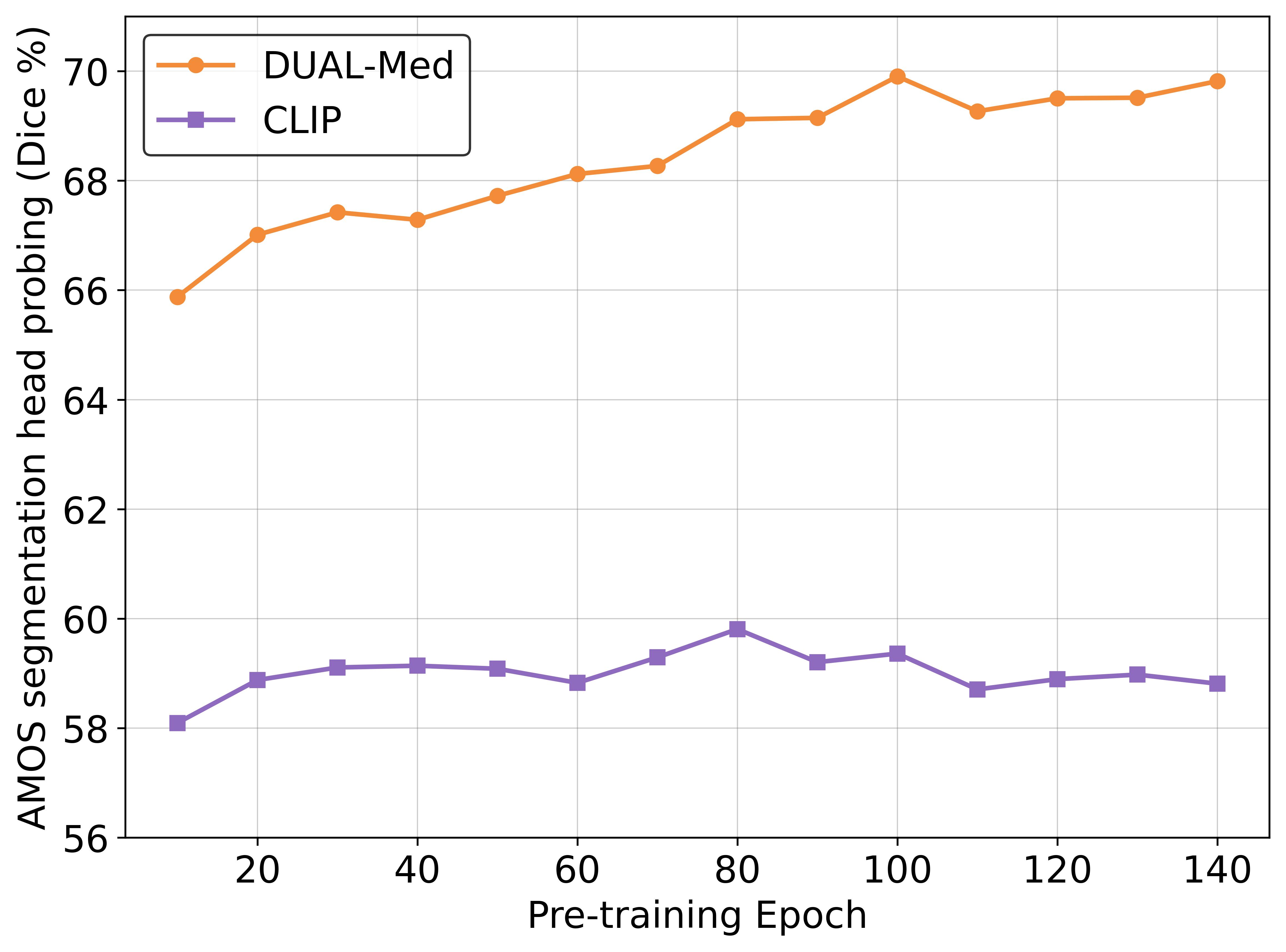}
\caption{AMOS segmentation head probing performance of \modelname{} and CLIP using checkpoints from different pre-training epochs.}
\label{fig:segmentation_epochs}
\end{figure}

\section{Additional Experiment}

\noindent\textbf{Efficacy of CLIP-SSL Combinations  (Complete Results):} (i) In Tab. 3 of the main manuscript, we report results for models using a ViT-L/14 backbone on the CT-RATE and AMOS downstream datasets, showing that \modelname{}$_L$ outperforms CLIP$_L$ and (CLIP+MAE)$_L$ on multiple tasks. Complete results on additional downstream datasets are provided in Tab.~\ref{tab:SSL_ViT_L_complete}. (ii) In Fig. 5 of the manuscript, we compared models pre-trained on CT-RATE under segmentation head probing on AMOS, demonstrating the effectiveness of our method across different pre-training datasets. Complete results on additional downstream datasets are reported in Tab.~\ref{tab:ctrate_pretrain_complete}. (iii) In addition to the qualitative comparison between \modelname{} and representative baselines in Fig.~4 of the main manuscript, we present qualitative results for CLIP+DINO-LGD and CLIP+iBoT-MTD in Fig.~\ref{fig:sample_seg_all}. These results suggest the limitations of these CLIP-SSL combination strategies in capturing fine-grained spatial features for segmentation.

\noindent\textbf{Anatomical Structure-Wise Segmentation Results:} To investigate model performance across anatomical structures of different sizes, we visualize structure-wise segmentation head probing results on TotalSeg++, including 16 relatively large and 16 relatively small structures. As shown in Fig.~\ref{fig:per_structure}, \modelname{} outperforms prior SOTAs on most structures in both size groups, consistent with the average performance reported in Tab. 1 and Tab. 2 of the manuscript. These results further support the effectiveness of \modelname{} in learning spatially informative representations for dense prediction.

\begin{figure*}[!htbp]
\centering
\includegraphics[width=1\textwidth]{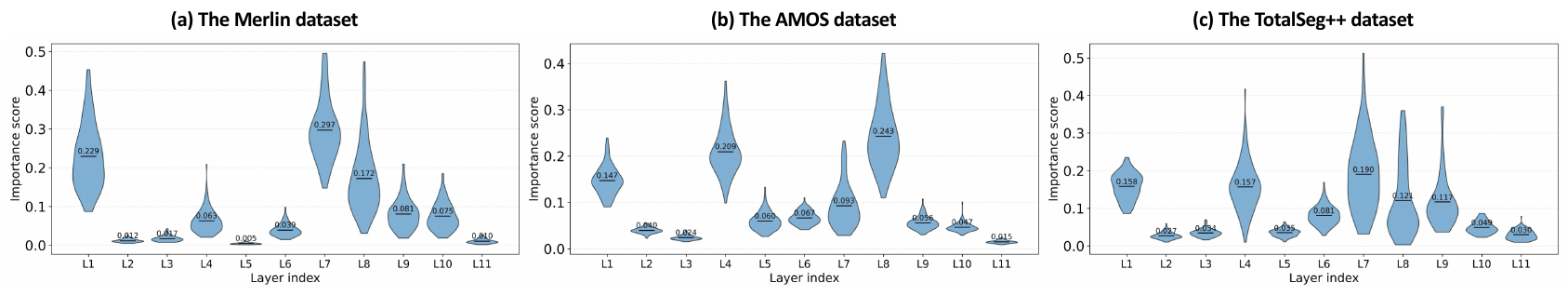}
\caption{Violin plots of per-layer importance scores for \modelname{} across 100 randomly selected samples from each of three datasets: (a) Merlin, (b) AMOS, and (c) TotalSeg++. \modelname{} is pre-trained on the Merlin dataset. The number within each violin indicates the mean importance score.}
\label{fig:score_violin}
\end{figure*}

\begin{figure*}[!htbp]
\centering
\includegraphics[width=1\textwidth]{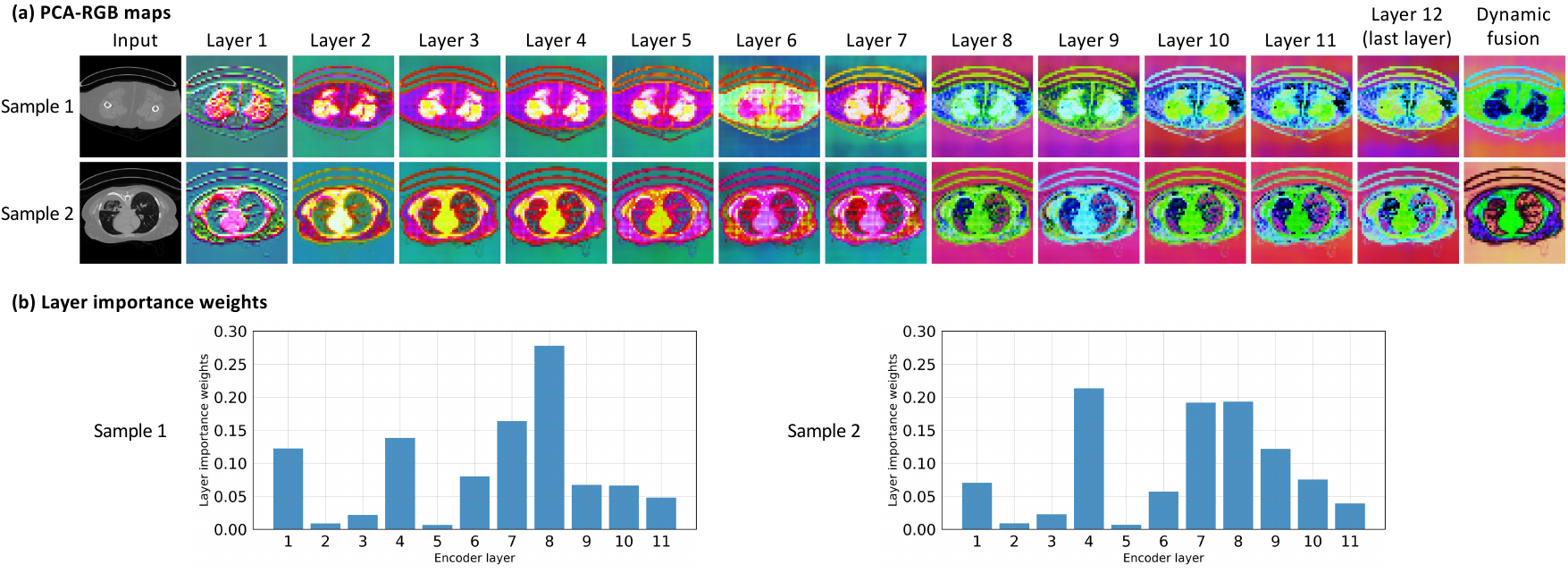}
\caption{Case study of two samples from the Merlin dataset: (a) PCA-RGB maps of features from individual encoder layers and the dynamically fused representation $\mathbf{H}_F$. PCA is applied independently to each feature map, with the first three principal components mapped to RGB channels. Colors indicate feature variation rather than fixed semantic classes. (b) Corresponding layer importance weights assigned by DyLF.}
\label{fig:per_layer_sample_visualization}
\end{figure*}

\noindent\textbf{Optimization Analysis of Vision-Only SSL Objectives:} To provide further insight into the limitations of DINO-LGD and iBoT-MTD in the main experiments (Tab.~2 of the manuscript), we visualize the image-text contrastive (ITC) and vision-only SSL losses during pre-training in Fig.~\ref{fig:loss_analysis}. While the ITC losses exhibit broadly similar convergence across all models, the DINO-LGD and iBoT-MTD losses show smaller relative reductions than the MAE and H-MIM losses. These patterns suggest that latent-space self-distillation objectives may be more challenging to optimize for 3D medical images in the evaluated CLIP-SSL setting~\cite{uelwer2025survey}.


\noindent\textbf{Effect of Pre-training Epochs:} To examine how representation quality evolves during pre-training, we evaluated \modelname{} and CLIP checkpoints saved every 10 epochs using segmentation head probing on AMOS. As illustrated in Fig.~\ref{fig:segmentation_epochs}, CLIP reaches its peak performance at epoch 80 but exhibits performance degradation with further pre-training. In contrast, \modelname{} consistently outperforms CLIP at all evaluated checkpoints. Its performance gradually improves during pre-training and remains stable after reaching its peak. These results suggest that \modelname{} better maintains representation quality for dense prediction during extended pre-training, mitigating the late-stage performance degradation observed in CLIP.

\noindent\textbf{Dynamic Layer Fusion Analysis:} To examine the input-adaptive behavior of DyLF, we used violin plots to visualize the distributions of per-layer importance scores across 100 randomly selected samples from each of three datasets. As shown in Fig.~\ref{fig:score_violin}, the importance scores vary across samples within each dataset, supporting input-dependent layer weighting. The distributions also reveal different layer preferences across datasets: for example, relatively high mean importance scores are assigned to layers $\{1, 7, 8\}$ on Merlin and layers $\{1, 4, 8\}$ on TotalSeg++. Moreover, the non-uniform mean scores indicate that DyLF retains distinct layer preferences rather than assigning equal weights to all layers. This is consistent with the design of G-Reg, which encourages the use of layers across depth groups while allowing flexible weighting within each group.

To further inspect the spatial patterns of the learned representations, we visualize the dense features of individual encoder layers and the dynamically fused features for two samples using PCA-RGB maps~\cite{simeoni2025dinov3}, together with their corresponding layer importance scores. As shown in Fig.~\ref{fig:per_layer_sample_visualization}(a), the visualizations exhibit varying spatial patterns across encoder depths. Some neighboring layers display similar patterns, such as layers 3--5 in Sample 1 and layers 6--7 in Sample 2, providing qualitative indications of potentially overlapping spatial information. Note that PCA is applied independently to each feature map; thus, these visualizations illustrate spatial organization rather than provide a direct measure of cross-layer feature similarity. Fig.~\ref{fig:per_layer_sample_visualization}(b) further shows that DyLF assigns relatively high weights to layers exhibiting distinct PCA-RGB spatial patterns. The dynamically fused representations appear more spatially coherent than those from individual layers, with sharper structural boundaries and less visual noise, suggesting that DyLF integrates complementary spatial information across encoder depths. These qualitative observations complement the quantitative improvements reported in Tab.~1, 2, and 4 of the manuscript and provide further support for the effectiveness of DyLF.

\end{document}